\documentclass[sigconf,nonacm]{aamas}

\usepackage{balance} 
\usepackage{amsmath,amsthm,mathtools}
\usepackage{tikz}
\usetikzlibrary{arrows.meta,positioning,fit,backgrounds,shapes.geometric,calc}
\usepackage{siunitx}
\usepackage{multirow}
\usepackage{dsfont} 
\usepackage{algorithm}
\usepackage[noend]{algpseudocode}
\usepackage{tabularx}
\usepackage{cleveref}
\usepackage{makecell}
\usepackage{booktabs}
\usepackage{placeins} 
\usepackage{adjustbox}

\makeatletter
\gdef\@copyrightpermission{
  \begin{minipage}{0.2\columnwidth}
   \href{https://creativecommons.org/licenses/by/4.0/}{\includegraphics[width=0.90\textwidth]{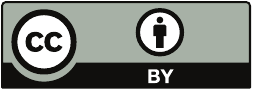}}
  \end{minipage}\hfill
  \begin{minipage}{0.8\columnwidth}
   \href{https://creativecommons.org/licenses/by/4.0/}{This work is licensed under a Creative Commons Attribution International 4.0 License.}
  \end{minipage}
  \vspace{5pt}
}
\makeatother

\setcopyright{none}
\acmConference[AAMAS 2027]{Findings of the 26th International Conference on Autonomous Agents and Multiagent Systems (AAMAS 2027)}
{3--7 May 2027}{Hanoi, Vietnam}{}

\submissionType{Preprint}

\title[Provably Safe Policy Optimisation]{Provably Safe Policy Optimisation: Formal Safety Guarantees for Greedy Policy Deployment without Test-Time Shielding}

\author{Maksim Anisimov}
\affiliation{
  \institution{Imperial College London}
  \city{London}
  \country{United Kingdom}}
\email{m.anisimov23@imperial.ac.uk}

\author{Matthew Wicker}
\affiliation{
  \institution{Imperial College London}
  \city{London}
  \country{United Kingdom}}
\email{m.wicker@imperial.ac.uk}

\author{Francesco Belardinelli}
\affiliation{
  \institution{Imperial College London}
  \city{London}
  \country{United Kingdom}}
\email{f.belardinelli@imperial.ac.uk}

\begin{abstract}
In safety-critical tasks, reinforcement learning (RL) agents must achieve a trade-off between reward maximisation and safety at test time. Lagrangian and constrained policy optimisation approaches are aimed at solving this problem but do not provide a formal guarantee of safe deployment. Shielding methods override the policy's unsafe action proposals at exploration and deployment and provide a provable safety guarantee. The learned policy itself may be unsafe, so shielding is essential at test time and incurs the cost of extra latency. We introduce \emph{\method{}} (\methodabb{}) -- a framework that provides a formal guarantee that the learned policy is \emph{safe at greedy deployment without test-time shielding}. The method uses a shield only during training in order to guarantee safe exploration and safe policy updates. The core idea of \methodabb{} is to \emph{internalise} the shield in the policy parameters, which in turn provides a safety certificate for the policy. Across six safe RL benchmarks, \methodabb{} is the only method that does not rely on a test-time shield while providing a formal safety guarantee and competitive total reward. Also, our method provides lower test-time latency than shielding methods since it does not rely on a shield during deployment.
\end{abstract}


\newcommand{\states}{\mathcal{S}}
\newcommand{\actions}{\mathcal{A}}
\newcommand{\Ex}{\mathbb{E}}
\newcommand{\dataset}{\mathcal{D}_{\mathrm{sh}}}

\newcommand{\proj}{\operatorname{Proj}}

\newcommand{\safe}{\mathrm{safe}}
\newtheorem{theorem}{Theorem}
\newtheorem{assumption}[theorem]{Assumption}
\theoremstyle{definition}
\newtheorem{definition}[theorem]{Definition}

\newtheorem{corollary}[theorem]{Corollary}

\newcommand{\method}{Provably Safe Policy Optimisation}
\newcommand{\methodabb}{PSPO}
\newcommand{\methodabbppo}{PPO-PSPO}
\makeatletter
\providecommand{\theHALG@line}{}
\renewcommand{\theHALG@line}{\thealgorithm.\arabic{ALG@line}}

\begin{document}




\maketitle
\begingroup
\renewcommand{\thefootnote}{}
\footnotetext{Accepted for publication in the Findings of the 26th International Conference on Autonomous Agents and Multiagent Systems (AAMAS 2027).}
\endgroup

\section{Introduction}\label{sec:intro}

Reinforcement learning (RL) optimises agent behaviour through interaction with an environment \citep{sutton2018reinforcement}, sometimes with an action correction mechanism to ensure that only safe actions are taken. This can lead to a policy that is safe only behind the action overriding layer, which incurs additional inference time, and fails when deployed without it \citep{garcia2015comprehensive,alshiekh2018safe}. This policy deployment is impermissible in safety-critical applications such as robotics, autonomous driving and infrastructure control~\citep{brunke2022safe,zhang2020deep,yu2023reinforcement}. Hence, safety must be addressed at test (deployment) time.

Existing safe RL methods are aimed at addressing this safety requirement. A shield can block unsafe actions during exploration and deployment \citep{alshiekh2018safe,jansen2020probabilistic}, but it certifies the \emph{shielded policy}, not the underlying nominal policy, so the policy may continue proposing unsafe actions. Lagrangian and constrained policy optimisation algorithms optimise total reward under expected cost constraints~\citep{achiam2017cpo,tessler2019reward,yang2022cup}. They consider safety of the nominal policy, but do not provide a formal safety guarantee and only \emph{encourage} safe policy updates.

This raises a question: can we provide a certificate that the policy will be safe at test time without an action correction mechanism? Our method, \method{} (\methodabb{}), shows that this is possible. \methodabb{} uses a shield during training for safe exploration and safe policy updates, but deploys the policy without the shield. That is, it requires neither action safety checks nor action corrections at test time since safety is a guaranteed property of the policy. Unlike CPO and Lagrangian methods, \methodabb{} ensures that policy updates lie inside a safe parameter region which is computed using the locally invariant domain (LID) framework~\citep{elmeckerplakolm2026safeupdates}. At greedy policy deployment, \methodabb{} provably selects safe actions \emph{without shielding}. \methodabb{} relies on the same assumptions as shield-based approaches, i.e. availability of a safety abstraction and value iteration. In contrast to them, \methodabb{} provides a neural policy that does not rely on the shield at deployment. Its idea is to turn the shield from an action filter into a training-time safety specification. Our main contributions are: (i) a shield-to-policy framework that combines safe exploration with certified nominal-policy updates, (ii) an update-informed LID expansion that provides reward optimisation with guaranteed greedy safety at enforcement checkpoints and (iii) an evaluation of \methodabb{} against baselines. The code and experimental settings are publicly available at \url{https://github.com/maxanisimov/provably-safe-policy-optimisation}.

\section{Related Work}\label{sec:related}

Table~\ref{tab:sota} compares relevant safe RL methods to \methodabb{} in terms of their test-time safety design. Those approaches are classified into three groups: Lagrangian, constrained policy optimisation (CPO) and shielding. Shielding methods use a shield -- an action-filtering mechanism synthesised from a safety abstraction of the environment. It prevents executing unsafe actions during training or deployment \citep{alshiekh2018safe}. Probabilistic shielding extends this idea to stochastic environments by providing a guarantee that a policy-shield composition satisfies a safety specification with a particular probability \citep{jansen2020probabilistic,hamelDeLeCourt2025probabilistic}. Note that shielding methods provide safety guarantees for the \emph{shielded} policy, i.e. removing the shield erases the formal guarantee. \methodabb{} uses shielding only at training -- for safe exploration and for a safety specification that enables computing safe parameter regions. In contrast to shield-based methods, \methodabb{} does not need a shield at greedy deployment and still provides a provable safety guarantee since it \emph{embeds} the shield into the neural policy. \citet{odriozola2023shielded} provide a comprehensive survey of shielding methods.

Lagrangian~\citep{tessler2019reward, stooke2020ppopid} methods optimise a primal--dual Constrained MDP (CMDP) objective by enforcing a bound on expected cumulative cost. The Lagrange multiplier adapts to constraint violations, while PID-Lagrangian updates reduce the dual variable oscillations and improve constraint satisfaction. Constraint-Sensitive Policy Optimisation (CSPO)~ \citep{belouadah2026cspo} further incorporates local distance to the constraint boundary into a primal--dual update to accelerate recovery from violations. These approaches do not provide a safety \emph{guarantee} for the policy -- constraint correction can lag behind policy learning, allowing intermediate policies to exceed the cost budget. Also, Lagrangian methods can be sensitive to dual-update settings which directly influence the reward-safety trade-off and constraint violations during training. In contrast, \methodabb{} allows a user to control how often to enforce safety on policy updates during reward-improving policy optimisation.

Constrained Policy Optimisation (CPO)~\citep{achiam2017cpo} constrains each policy update using a KL trust region and a local surrogate for expected cumulative cost with a bound on worst-case constraint degradation. CUP (Constrained Update Projection)~\citep{yang2022cup} replaces the second-order CPO update with a first-order constrained update and projection procedure with tighter performance bounds. Their guarantees concern the expected cost of the stochastic policy under its state distribution (see Appendix~\ref{app:reachability-vs-const-function} for discussion). CPO must estimate a cost critic and uses the KL trust region to control the error of that estimation. \methodabb{}, like shielding methods, uses a shield and formally certifies a safety specification. This is achieved by constructing a parameter region in which every policy selects a safe greedy action in any safety-critical state. Finally, RL-SGF~\citep{mestres2025anytime} is aimed at providing a guarantee that a policy update is safe \emph{with high probability} at any stage of training. It estimates the total reward, total cost and their gradients for the current policy and uses those to compute a high-probability safe update by solving a quadratic program. Its probabilistic guarantee holds only for finite-horizon CMDPs and requires knowledge of smoothness bounds.

\begin{table}[t]
\centering
\small
\begin{tabularx}{\columnwidth}{
@{}
>{\raggedright\arraybackslash}p{0.2\columnwidth}
>{\raggedright\arraybackslash}X
>{\raggedright\arraybackslash}X
>{\raggedright\arraybackslash}X
@{}
}
\toprule
Method family &
Safety specification &
Safety object &
Safety guarantee \\
\midrule
Lagrangian~\citep{ray2019ppolagrangian,stooke2020ppopid,belouadah2026cspo} 
&
Expected total cost & Stochastic policy & None \\
CPO~\citep{achiam2017cpo,yang2022cup} 
& Expected total cost & Stochastic policy & Analytical bound \\
RL-SGF~\citep{mestres2025anytime} 
& Expected total cost & Stochastic policy & Probabilistic \\
Shielding~\citep{alshiekh2018safe}
& Unsafe-state reachability & Shielded policy & Formal \\
\textbf{\methodabb{} (ours)} &
\textbf{Unsafe-state reachability} & \textbf{Greedy policy} & \textbf{Formal} \\
\bottomrule
\end{tabularx}
\caption{Comparison of state-of-the-art safe RL methods with \methodabb{} in terms of test-time safety.}
\label{tab:sota}
\vspace{-25pt}
\end{table}

\section{Preliminaries}\label{sec:prelim}

\paragraph{Markov Decision Process.}
In safe reinforcement learning, an environment is modelled via a labelled Markov Decision Process (MDP) \(
\mathcal M=(\mathcal S,\mathcal A,P,r, \rho_0,\gamma, AP, L) \), where \(\mathcal S\) is the state space, \(\mathcal A\) is the action space, \(P\) is the transition kernel, \(r\) is the reward function, \(\rho_0\) is the initial-state distribution, and \(\gamma\) is the reward
discount factor, \(AP\) is the set of atomic propositions and \(L: \mathcal{S} \rightarrow 2^{AP}\) is a labelling function. We write \(\mathcal A(s)\) for the set of actions available at state \(s\). For more details about MDPs, see~\citet{sutton2018reinforcement}. A neural policy
(\emph{actor}) \(\pi_\theta(a\mid s)\), parametrised by
\(\theta\in\mathbb R^p\), produces logits \(z_\theta(s,a)\).
We denote \( J_R(\pi_\theta) = \mathbb E_{\pi_\theta}[\sum_t\gamma^t r_t]\) as the expected discounted return (also called total reward) of the policy, which it learns to maximise during training. At deployment,
we consider deterministic \emph{greedy execution}:
\begin{equation*}
    \mu_\theta(s)
    \in
    \arg\max_{a\in\mathcal A(s)} z_\theta(s,a).
    \label{eq:greedy-policy}
\end{equation*}

\paragraph{Safety Specification.}
We use probabilistic unsafe-state reachability as a safety specification. Let $\mathcal U\subseteq\mathcal S$ denote the set of unsafe states. For a trajectory $\tau=(s_0,a_0,s_1,a_1,\ldots)$, define the first hitting time of $\mathcal U$ as \(     T_{\mathcal U} := \inf\{t > 0 : s_t\in\mathcal U\}, \label{eq:hitting-time} \) with $T_{\mathcal U}=\infty$ if $\mathcal U$ is never reached. We require
\(\mathbb{P}_{\tau\sim\pi,\,s_0\sim\rho_0}
\left(T_{\mathcal U}<\infty\right)
\leq \delta\), where $\delta\in[0,1]$ is the tolerated probability of ever reaching an unsafe state.

\paragraph{Safety Shield.} Shield synthesis does not require the reward function, but requires a model of the environment sufficient to reason about safety. This model is called \emph{safety abstraction of the MDP} and is denoted by \( \mathcal M_{\safe} = (\bar{\mathcal S},\mathcal A,\bar P,\bar\rho_0,\bar{\mathcal U})\),
where \(\bar{\mathcal S}\) is an abstract state space, \(\bar P\) describes safety-relevant transitions, \(\bar\rho_0\) is the safety-relevant initial-state distribution and \(\bar{\mathcal U}\subseteq\bar{\mathcal S}\) is the set of unsafe abstract states. \(\alpha: \mathcal S \rightarrow \mathcal{\bar{S}}\) maps the original state space to the state space of \( \mathcal M_{\safe}\). Like shielding methods, \methodabb{} assumes that the safety abstraction is available and uses a shield synthesised in it. Shield synthesis provides a shield and computes the optimal safety-risk value \( V^\star_{\mathrm{risk}}(\bar s)
:= \inf_{\pi} \mathbb{P}_{\tau\sim\pi} \left( T_{\bar{\mathcal U}}<\infty \mid \bar s_0=\bar s \right) \), which is the minimum probability of reaching an unsafe state when starting from the state \(\bar s\). We use that to define the \emph{minimum feasible risk from the starting state}: \(\delta^{\star} = \mathbb{E}_{\bar{s}_0~\sim\bar{\rho_0}} [ V^\star_{\mathrm{risk}}(\bar s_0) ]\).
For finite safety abstractions, \(V_{\mathrm{risk}}^{\star}(\bar s)\) can be obtained using dynamic programming, linear programming or sound value iteration. The corresponding optimal safety state--action value and the \emph{safety shield} are defined as
\begin{equation*}
\begin{aligned}
    Q_{\mathrm{risk}}^{\star}(\bar s,a)
    &=
    \sum_{\bar s'}
    \bar P(\bar s'\mid\bar s,a)
    V_{\mathrm{risk}}^{\star}(\bar s'),\\
    H(s)
    &=
    \arg\min_{a\in\mathcal A(s)}
    Q_{\mathrm{risk}}^{\star}(\alpha(s),a).
\end{aligned}
\label{eq:safety-shield}
\end{equation*}
\( H(s) \) maps a state into the set of actions that preserve the minimum probability of reaching an unsafe state under safety-optimal continuation. Any policy that selects only actions from \(H(s)\) at every state attains the maximum safety probability of its trajectory. Depending on the stochasticity of the MDP, the shield either provides a deterministic or probabilistic safety guarantee.

The shield is typically used as an action correction mechanism~\citep{alshiekh2018safe,hamelDeLeCourt2025probabilistic}. During training, whenever the policy proposes an action outside \(H(s)\) at exploration, the shield replaces it with an action in \(H(s)\). When the required safety probability is maximal, shielded exploration executes only safety-optimal actions. \methodabb{} uses the same shield not only for safe exploration, but also for verification of neural policy updates against a safety specification.

\paragraph{Problem Statement.}
We consider MDPs with finite discrete state-action spaces in which every state \(s\) is labelled via \(L\) as either safe (\(s \notin \mathcal U\)) or unsafe (\(s \in \mathcal U\)). The shield synthesis allows us to identify both the minimum failure probability and the actions that preserve it. The shield's output must be matched by the policy only in \emph{safety-critical states}:

\begin{definition}[Safety-critical states]
The set of \emph{safety-critical states} \(\mathcal S_{\mathrm{crit}}=\{s\in\mathcal{S}\setminus \mathcal{U}:H(s)\neq\mathcal A(s)\}\) is the set of states in which selecting an action outside \(H(s)\) can reduce a safety probability and which do not belong to the unsafe set \(\mathcal{U}\).  
\end{definition}

\begin{definition}[Safe greedy policies]
We define the set of \emph{safe greedy policies} \(\Pi_{\safe}\), i.e. the set of policies that attain the minimum achievable unsafe-state reachability probability \emph{at greedy execution}, as
\begin{equation*}
    \Pi_{\safe}
    =
    \left\{
        \pi_\theta:
        \mu_\theta(s)\in H(s),
        \quad
        \forall s\in\mathcal S_{\mathrm{crit}}
    \right\}.
    \label{eq:safe-policy-set}
\end{equation*}
\end{definition}
We focus on \emph{provable safety at greedy execution} because it is the most common deployment mechanism in RL. Ultimately, \methodabb{} seeks to maximise the total discounted return within the class of safe greedy policies \(\Pi_{\safe}\):
\begin{equation*}
    \max_{\pi_\theta\in\Pi_{\safe}}
    J_R(\pi_\theta).
    \label{eq:safe-rl-objective}
\end{equation*}
Thus, \methodabb{} first restricts the parametrised policy class to policies whose greedy execution is in line with the safety shield and then optimises the total reward within that class.

\section{\method{}}\label{sec:methodology}

Similarly to shielding methods, \methodabb{} uses a safety shield at training time and provides a formal safety guarantee at test time. In contrast to shield-based approaches, \emph{\methodabb{} provides a provable safety guarantee for greedy deployment without the shield}, i.e., \methodabb{} internalises the shield into a policy during policy optimisation. Algorithm~\ref{alg:\methodabb{}} summarises \methodabb{}. At the initial stage (lines 1-3), it fits a safe initial policy (Section~\ref{sec:\methodabb{}-init}) by means of \textit{augmented behavioural cloning} on the shield-induced dataset. In the RL loop (lines 4-13), \methodabb{} performs \textit{shielded exploration} (Section~\ref{sec:\methodabb{}-shield}) and constrains reward-driven updates to be inside safe parameter regions (LIDs) (Section~\ref{sec:\methodabb{}-lids}). Implementation details are in Appendices~\ref{app:init-details} and~\ref{app:shielded-exploration-and-semantics}, and formal proofs are in Appendix~\ref{app:proofs}.

\begin{algorithm}[!tbp]
\caption{\method{} (\methodabb{})}
\label{alg:\methodabb{}}
\footnotesize
\begin{algorithmic}[1]
\Require shield $H(s)$; neural policy $\pi_\theta$; safety enforcement frequency $\nu$

\State $\dataset = \{(s,H(s)) : s \in \mathcal{S}_{\mathrm{crit}}\}$
\Comment{create safe behaviour dataset}

\State $\theta_0 \gets \Call{SafeInitialise}{\dataset}$
\Comment{fit safe initial policy on $\dataset$ (Sec.~\ref{sec:\methodabb{}-init}, Appendix~\ref{app:init-details})}

\State $\theta^{\mathrm{safe}}_{0} \gets \theta_0$
\Comment{store the most recent safe parameter checkpoint}

\For{$k=0,1,\ldots,K-1$}

    \State $B_k \gets \Call{ShieldedRollout}{\pi_{\theta_k},\mathcal{H}}$
    \Comment{shielded exploration (Sec.~\ref{sec:\methodabb{}-shield}, Appendix~\ref{app:shielding})}

    \State $\tilde{\theta}_{k+1}
    \gets
    \Call{Update}{\theta_k,B_k}$
    \Comment{propose reward-based update using RL method}

    \State \(\text{enforce}\_\text{safe}\_\text{update}\) = $(k+1)\bmod\nu = 0$ \textbf{or} $k+1=K$

    \If{\(\text{enforce}\_\text{safe}\_\text{update}\)}

        \State $\theta_{k+1}
        \gets
        \Call{SafePolicyUpdate}
        {\theta^{\mathrm{safe}}_{k},\tilde{\theta}_{k+1},\dataset}$
        \Comment{(Sec.~\ref{sec:\methodabb{}-lids}, Appendix~\ref{app:safe-update})}

        \State $\theta^{\mathrm{safe}}_{k+1} \gets \theta_{k+1}$
        \Comment{update the last safe checkpoint}

    \Else
        \State $\theta_{k+1} \gets \tilde{\theta}_{k+1}$
        \Comment{allow uncertified intermediate update}
        \State $\theta^{\mathrm{safe}}_{k+1} \gets \theta^{\mathrm{safe}}_{k}$         \Comment{keep storing the last safe checkpoint}
    \EndIf

\EndFor

\State \Return greedy policy
$\mu_{\theta_K}(s)=\arg\max_a z_{\theta_K}(s,a)$

\end{algorithmic}
\end{algorithm}

\begin{figure}[t]
    \centering
    \begin{tikzpicture}[
        font=\footnotesize,
        node distance=2mm and 6mm,
        box/.style={
            draw, rounded corners=2pt, align=center,
            text width=0.43\columnwidth,
            inner xsep=3pt,
            inner ysep=2pt,
            fill=teal!50
        },
        aux/.style={
            draw, rounded corners=2pt, align=center,
            text width=0.2\columnwidth,
            inner xsep=3pt,
            inner ysep=2pt,
            fill=green!20
        },
        arrow/.style={-{Latex[length=1.5mm]}, thick}
    ]

    \node[box] (init) {
        \textbf{1. Safe initialisation}\\
        Fit $\pi_{\theta_0}$ to $H$-safe actions.\\
        Certify safety of $\theta_0$.
    };

    \node[box, below=of init] (explore) {
        \textbf{2. Safe exploration}\\
        Execute $\pi_{\theta_k}$ via shield $H$.\\
        Collect safe trajectories.
    };

    \node[box, below=of explore] (update) {
        \textbf{3. Safe policy update}\\
        Compute $\tilde{\theta}_{k+1}$.\\
        Project onto $\Theta_k^{\mathrm{safe}}$ if needed.
    };

    \node[aux, right=of init] (shield) {
        \textbf{Safety shield}\\
        $H(s)$
    };

    \node[aux, right=of update] (region) {
        \textbf{Safe\\parameter region}\\
        $\Theta_k^{\mathrm{safe}}$
    };

    \draw[arrow] (init) -- (explore);
    \draw[arrow] (explore) -- (update);

    \draw[arrow] (update.west)
        to[out=180,in=180,looseness=0.8]
        node[left, align=center]
        {\scriptsize policy\\[-1pt] $\pi_{\theta_{k+1}}$}
        (explore.west);

    \draw[arrow, dashed] (shield.west) -- (init.east);
    \draw[arrow, dashed] (shield.west) -- (explore.east);
    \draw[arrow] (shield.south)
        to[out=-90,in=90]
        node[right, font=\scriptsize, align=center]
        {LID\\[-1pt] framework}
        (region.north);
    \draw[arrow, dashed] (region.west) -- (update.east);

    \end{tikzpicture}
    \caption{\methodabb{} pipeline.}
    \Description{Three-stage \methodabb{} pipeline:
    safe initialisation, shielded exploration, and certified
    safe policy updates. The shield supplies safe actions
    and the certified parameter region constrains
    reward-driven updates.}
    \label{fig:\methodabb{}-diagram}
\end{figure}

\subsection{Stage 1: Safe policy initialisation}
\label{sec:\methodabb{}-init}
\methodabb{} initialises a policy without reward signal by behavioural cloning to the shield-derived safe behaviour dataset \(\dataset=\{(s,H(s)):s\in\mathcal S_{\mathrm{crit}}\}\). This dataset essentially stores all safety-critical states and their safe action sets. The initialisation objective combines three terms:
\begin{equation}
\mathcal L_{\mathrm{init}}
=\mathcal L_{\mathrm{safe}}
+\lambda_{\mathrm{mar}}\mathcal L_{\mathrm{mar}}
+\lambda_{\mathrm{ent}}\mathcal L_{\mathrm{ent}},
\label{eq:init-policy-loss}
\end{equation}
where $\mathcal L_{\mathrm{safe}}$ concentrates probability mass on safe actions, $\mathcal L_{\mathrm{mar}}$ encourages every safe action logit to exceed every unsafe action logit by a margin and $\mathcal L_{\mathrm{ent}}$ discourages preference among safe actions. The last term is equivalent, up to normalisation, to encouraging the conditional distribution over safe actions to remain close to uniform. The initial actor is accepted only after exhaustive checking confirms a safe greedy action, the target safe--unsafe margin and the required safe-action entropy on $\dataset$. These conditions provide a safe initialisation $\theta_0$ for subsequent reinforcement learning. Figure~\ref{fig:\methodabb{}-policiy-init} illustrates the role of each loss term in shaping the action logits at a safety-critical state. More details on this stage, including the loss terms and safe initialisation algorithm, are provided in Appendix~\ref{app:init-details} (Algorithm~\ref{alg:safe-initialise}).

\subsection{Stage 2: Shielded exploration}
\label{sec:\methodabb{}-shield}
During reinforcement learning stage, \methodabb{} uses standard shielded exploration, e.g., \citep{alshiekh2018safe}. At state $s$, the policy proposes $\tilde a\sim\pi_\theta(\cdot\mid s)$. If $\tilde a\in H(s)$, it is executed; otherwise, the shield replaces it with a safety-optimal action. Thus, data collection is protected throughout the entire training procedure. Implementation details can be found in Appendix~\ref{app:shielded-exploration-and-semantics} (Algorithm~\ref{alg:shielded-rollout}). 

\subsection{Stage 3: Safe policy updates}
\label{sec:\methodabb{}-lids}

The final stage of \methodabb{} turns the locally invariant domain framework~\citep{elmeckerplakolm2026safeupdates} into a mechanism for reward-improving policy updates within safe parameter regions. This step is akin to 
\textit{trust-region methods} (e.g. CPO): 
\methodabb{} restricts the step size of the policy updates 
to preserve safety while improving reward. 
A key difference lies in what constitutes the safe region. In CPO, the safe region is defined by the KL divergence from the previous policy
in order to reduce the cost function approximation error. 
However, it does not guarantee that every policy inside the region satisfies a given safety constraint. \methodabb{} instead constructs a \emph{provably safe parameter region} -- every policy inside the LID is formally verified to satisfy the safety specification. 

\subsubsection{Safe update enforcement.}
Projection onto safe parameter region after every optimisation step in the RL loop provides the strongest per-update guarantee. However, this can incur high training computational costs in big environments and may make reward optimisation inefficient. For example, a reward-improving trajectory in parameter space may temporarily leave the certified region before reaching a high-performing safe policy. Therefore, \methodabb{} introduces a configurable \emph{safety enforcement frequency} $\nu$. Define the set of \emph{certified safe checkpoints} by \(\mathcal C_\nu = \bigl\{k\in\{0,\ldots,K-1\}:{}(k+1)\bmod\nu=0\lor\ k=K-1\bigr\}\). This set always includes the final optimisation step \(K-1\). When $\nu=1$, \methodabb{} enforces safety after every update. For \(\nu>1\), the RL optimiser is allowed to traverse uncertified parameter regions between certified safe checkpoints. Because the final policy update is always included in \(\mathcal C_\nu\), the learned policy is guaranteed to be safe at test time without shielding for any \(\nu\).

\subsubsection{Locally invariant domain for safe RL} Safety is guaranteed by performing updates inside the LIDs. For our reachability safety specification, we define a locally invariant domain as follows:
\begin{definition}[Locally Invariant Domain for Safe RL] Given a neural policy \(\pi_{\theta}\) trained in an MDP \(\mathcal{M}\), a parameter region \(\Theta^{\mathrm{safe}}\) is a provably safe parameter region if
\begin{equation*}
    \forall \theta' \in \Theta^{\mathrm{safe}}: \; \mathbb{P}_{\bar s \sim \bar{\rho}_0, \tau\sim\mu_{\theta'}}
    \bigl(T_{\mathcal U} < \infty\bigr) = \delta^{\star}.
\end{equation*}
\end{definition}

We use the terms \textit{locally invariant domain} and \textit{safe parameter region} interchangeably. \citet{elmeckerplakolm2026safeupdates} note that while computing a large LID can be beneficial, biasing its growth in a useful way can be better than strictly increasing its size. In safe RL, we have access to reward-driven updates which provide this useful bias. Thereby, we adjust standard LID expansion procedure by introducing \emph{LID with maximal reward bias}:
\begin{definition}[Locally Invariant Domain with Maximal Reward Bias] Suppose we have a neural policy \(\pi_{\theta}\) trained in an MDP \(\mathcal{M}\) and a reward-driven proposed update \(\tilde{\theta}\). A parameter region \(\Theta^{\mathrm{safe}}\) is a provably safe parameter region with a maximal reward bias if it is a solution to the following optimisation problem:
\begin{equation}
    \begin{aligned}
    \min_{\Theta} & \quad D(\Theta, \tilde{\theta}) \; \\
    \text{s.t. } & \quad \forall \theta' \in \Theta: \; \mathbb{P}_{\bar s \sim \bar{\rho}_0, \tau\sim\mu_{\theta'}}
    \bigl(T_{\mathcal U} < \infty\bigr) = \delta^{\star},\\
    & \quad \theta^{\mathrm{safe}}_{k} \in \Theta,\\
    \end{aligned}
    \label{eq:lid-growth-theoretical-problem}
\end{equation} 
\end{definition}
where \(D(\cdot, \cdot)\) is the distance measure. This optimisation problem reflects the fact that large LIDs do not necessarily contain high-performing policies. Our LID expansion strategy uses updates informed by the total reward gradients to grow \(\Theta\) towards the proposed update \(\tilde{\theta}\) as much as possible.

\subsubsection{Safety verification.}
We leverage a rank-one zonotope bound propagation to verify that the safety constraint is satisfied in Eq.~\ref{eq:lid-growth-theoretical-problem}. In general, any neural network verification method can be used. At state \(s\), a greedy policy is verified to be safe if its highest safe logit is greater than the highest unsafe logit:
\begin{equation}
  m(s;\theta) = \max_{a\in H(s)} z_{\theta}(s,a) - \max_{b\notin H(s)} z_{\theta}(s,b).
\label{eq:exact-margin}
\end{equation}

Suppose we want to verify that every policy is safe at greedy execution inside the parameter space \(\Theta\). IBP produces logit bounds: \(z_{\theta}(s,a)\in [\underline z(s,a;\Theta),\overline z(s,a;\Theta)]
\; \forall\theta\in\Theta
\). Using the logit bounds, we compute the \emph{worst-case safe-unsafe logit margin} inside \(\Theta\): \( \;\underline{m}(s;\Theta) = \max_{a\in H(s)}
  \underline{z}_{\theta}(s,a) - \max_{b\notin H(s)} \overline{z}_{\theta}(s,b) \). From this, we derive a sound safety verification procedure for a parameter region: 
\begin{definition}[Provably safe parameter region] A parameter region \(\Theta\) is provably safe if its worst-case margin \(\underline{m}(s;\Theta)\) is positive in every safety-critical state:
\begin{equation*}
\begin{aligned}
&\forall s \in \mathcal{S}_{\mathrm{crit}}:
  \underline{m}(s;\Theta) > 0 \\
&\quad \implies \forall \theta' \in \Theta:
  \mathbb{P}_{\substack{ \bar s \sim \bar{\rho}_0\\\tau \sim \mu_{\theta'}}}
  \bigl(T_{\mathcal U} < \infty\bigr) = \delta^{\star}.
\end{aligned}
\end{equation*}
\label{def:parameter-region-verification}
\end{definition}
 
\begin{figure}[t]
    \centering
    \includegraphics[width=1\linewidth]{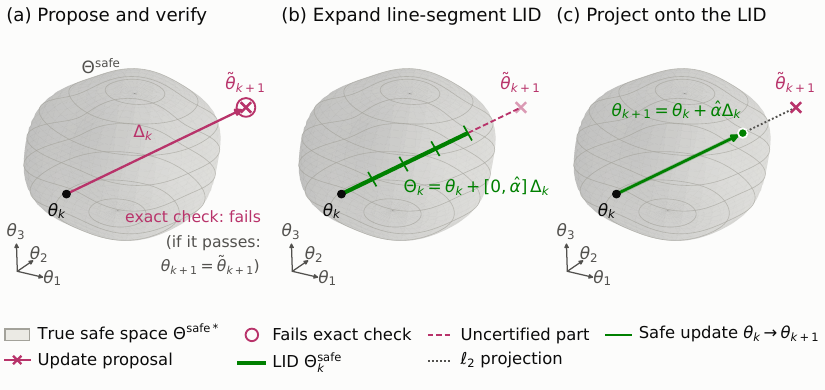}
    \caption{Safe policy update stage of \methodabb{} (at a safety enforcement checkpoint \(k\)).}
    \label{fig:safe-policy-update}
\end{figure}

\subsubsection{Implementation of LID expansion with reward bias.}
Theoretically, we want to solve the optimisation problem in Eq.~\ref{eq:lid-growth-theoretical-problem} to compute the LID with maximal reward bias. This problem is intractable over arbitrary parameter spaces, so a practical implementation requires choosing the shape of the LID. For our default version, we consider LIDs to be line segments between the last safe checkpoint and the proposed update. We denote the update proposal relative to the last safe checkpoint as
\begin{equation}
    \Delta_k
    \coloneqq \tilde\theta_{k+1}-\theta^{\mathrm{safe}}_k.
\label{eq:proposed-update}
\end{equation}
We grow the LID from \(\theta^{\mathrm{safe}}_k\) only in the direction proposed by the RL optimiser (Figure~\ref{fig:safe-policy-update}). \methodabb{} proposes, to our knowledge, a novel approach to safe updates by using line segments. It restricts a LID to the straight path between the last safe checkpoint and proposed RL update:
\begin{equation}
    \mathcal Z_k(a,b)
    = \bigl\{
        \theta^{\mathrm{safe}}_k+t\,\Delta_k
        : t\in[a,b]
      \bigr\},
    \; 0\leq a\leq b\leq1.
\label{eq:segment-lid}
\end{equation}
We represent this segment as a rank-one zonotope, with centre \( \theta^{\mathrm{safe}}_k+\frac{a+b}{2}\Delta_k \) and generator \( \frac{b-a}{2}\Delta_k \). At a safety enforcement checkpoint, \methodabb{} seeks the largest certified step \(\alpha\) by solving
\begingroup
\setlength{\jot}{1pt}
\begin{equation}
\begin{aligned}
\max_{0\leq\alpha\leq1}\quad &\alpha\\
\text{s.t.}\quad
&\underline m(s;\mathcal Z_k(t_{i-1},t_i))>0,\\
&\forall(s,i)\in\mathcal S_{\mathrm{crit}}\times\{1,\dots,L\},\\
&t_i=\tfrac{i}{L}\alpha,\quad i=0,\dots,L
\end{aligned}
\label{eq:segment-lid-optimisation}
\end{equation}
\endgroup

and returning
\(\Theta^{\mathrm{safe}}=\mathcal Z_k(0,\hat\alpha)\), where \(\hat\alpha\) is the certified step found by the search. The first constraint requires the logit margin (Eq.~\ref{eq:exact-margin}) to be positive for all safety-critical states, which implies that a greedy policy is provably safe. The second constraint partitions \([0,\alpha]\) into \(L\) equal sub-segments. Their union is exactly \(\mathcal Z_k(0,\alpha)\), so certifying safety of every sub-segment certifies the entire LID. The final constraint restricts the maximum update to the update proposed by the RL algorithm. Hence, \methodabb{} can be interpreted as a \emph{safety-aware mechanism for learning-rate adaptation}. Given a reward-based  update proposal \(\widetilde{\theta}_{k+1} = \theta_k^{\mathrm{safe}}+\Delta_k\), \methodabb{} finds the largest certifiable step fraction \(\alpha_k\in[0,1]\) along the proposed update direction and sets \(\theta_{k+1}=\theta_k^{\mathrm{safe}}+\alpha_k\Delta_k\). This effectively adjusts the update learning rate while preserving the direction proposed by the underlying RL optimiser.

\paragraph{Safe update.}
LID expansion is performed at every safety enforcement checkpoint if the exact safety verification fails. \(\tilde\theta_{k+1}\) is verified \emph{exactly} for safety using the safety shield and is accepted as is if verification is successful. If the verification fails, the update is projected onto the safe region. For default \methodabb{} with line segment, the projected proposal is the certified
segment endpoint,
\begin{equation}
    \theta_{k+1}
    = \theta^{\mathrm{safe}}_k+\hat\alpha_k\,\Delta_k,
\end{equation}
where \(\alpha_k\) is the maximum number between 0 and 1 that makes the update safe. This uses the reward-driven proposal to guide the construction of a certified parameter region, allowing safety enforcement to account for the direction of the optimiser's intended improvement.

Since the safe parameter region is not necessarily convex, a safe update proposal may be separated from the last safe checkpoint by unsafe parameter regions. Thus, using only on the certified line segment from the last safe checkpoint to the proposed update can restrict reward-improving updates. This is why we also perform an exact safety check of the update proposal and use the projection onto the safe line segment only if the check fails.

\label{page:\methodabb{}-main-end}

\subsection{Formal safety guarantees}
\label{sec:guarantee}

Let
\(
\delta^\star
:=
\inf_{\pi}
\mathbb{P}_{\substack{
s_0\sim\rho_0\\
\tau\sim\pi
}}
\left(T_{\mathcal U}<\infty\right)
\)
denote the minimum achievable probability of reaching the unsafe set \(\mathcal U\) under the initial state distribution \( \rho_0 \) and policy-induced trajectory distribution \(\pi \). \methodabb{} inherits the following assumption from the shielding methods:

\begin{assumption}[Optimal safety shield]
\label{ass:shield}
A safety shield \(H\) is available such that policies restricted to actions in \(H(s)\) attain the optimal reachability level \(\delta^\star\).
\end{assumption}

Under Assumption~\ref{ass:shield}, \methodabb{} provides safety guarantees during exploration, at safe enforcement checkpoints and at greedy deployment:

\begin{theorem}[Safe exploration guarantee]
\label{thm:safe-exploration}
During shielded exploration,
\(
\mathbb{P}
\left(T_{\mathcal U}<\infty\right)
=
\delta^\star.
\)
\begin{proof}[Proof sketch]
    At shielded exploration, any proposed action outside of \(H(s)\) is replaced with an action inside \(H(s)\). Thus, \(a_t \in H(s)\) at every time step regardless of the policy parametrisation. By Assumption~\ref{ass:shield}, the exploration policy has the minimum risk \(\delta^{\star}\).
\end{proof}
\end{theorem}

\begin{theorem}[Safe policy updates guarantee]
\label{thm:safe-update}
Let \(k\) be a safety enforcement checkpoint. Then the resulting greedy policy
\(
\mu_{\theta_{k+1}}(s)\in H(s)
\;
\forall s\in\mathcal S_{\mathrm{crit}}.
\)
Therefore,
\(
\mathbb{P}_{\substack{
s_0\sim\rho_0\\
\tau\sim\mu_{\theta_{k+1}}
}}
\left(T_{\mathcal U}<\infty\right)
=
\delta^\star.
\)
\begin{proof}[Proof sketch]
    The initial parametrisation \(\theta_0\) is certified to induce a safe greedy neural policy. At each safety enforcement checkpoint, the proposed RL update is either verified to be safe, projected onto a certified LID or replaced with the last known safe parametrisation. Since \(\underline{m}(s;\Theta)\leq m(s;\theta) \; \forall \theta \in \Theta\), a positive logit margin guarantees \(\mu_\theta(s)\in H(s)\) in every safety-critical state.
    Hence, shield admissibility is preserved at each safety enforcement checkpoint. By Assumption~\ref{ass:shield}, the final greedy policy has the minimal risk \(\delta^{\star}\).
\end{proof}
\end{theorem}

\begin{corollary}[Safe greedy deployment guarantee without test-time shielding]
\label{cor:test-time-safety}
Denote the last policy optimisation checkpoint index as \(K\). Since \methodabb{} performs safety enforcement at termination, the final greedy policy \(\mu_{\theta_K}\) satisfies
\[
\mathbb{P}_{\substack{
s_0\sim\rho_0\\
\tau\sim\mu_{\theta_K}
}}
\left(T_{\mathcal U}<\infty\right)
=
\delta^\star.
\]
Hence, \(\mu_{\theta_K}\) can be deployed without shielding with a formal test-time safety guarantee.
\begin{proof}[Proof sketch]
    By construction, \(K-1\in\mathcal C_\nu\) for any enforcement frequency \(\nu\). Thus, Theorem~\ref{thm:safe-update} applies to the final parametrisation \(\theta_K\) as well. This guarantees that the unshielded greedy policy \(\mu_{\theta_K}\) has the minimal risk \(\delta^{\star}\).
\end{proof}
\end{corollary}
We search for the optimal greedy policy in the space of safe policies, which we guarantee to exist:
\begin{theorem}[Existence of greedy optimal policy in the space of safe policies]
    Suppose we have a safety-optimal shield \(H(s)\) with minimal interference~\citep{alshiekh2018safe} synthesised in the MDP \(\mathcal M\). Then, there exists a safe greedy policy \(\mu^{\star}\) in this MDP, i.e. it is admissible to the shield actions, which has the highest total reward among safe policies.
\begin{proof}
    Let us convert the MDP \(\mathcal M=(\mathcal S,\mathcal A,P,\rho_0,r,\gamma)\) into its safe version \(\mathcal M_{\mathrm{safe}}\) in which only safe actions are allowed: \(\mathcal M_{\mathrm{safe}} = (\mathcal S,\mathcal \{H(s)\}_{s \in \mathcal S},P,\rho_0,r,\gamma)\). \(\mathcal M_{\mathrm{safe}}\) is a finite discounted MDP. So, the established optimality result for MDPs applies to it: there exists a greedy policy which is optimal with respect to action-value function of \(\mathcal M_{\mathrm{safe}}\).
\end{proof}
\end{theorem}
Full proofs of Theorems~\ref{thm:safe-exploration}--\ref{thm:safe-update} and Corollary~\ref{cor:test-time-safety} are provided in Appendix~\ref{app:proofs}. To the best of our knowledge, \methodabb{} is the first policy optimisation method to provide a formal safety guarantee for greedy deployment without shielding at test time. Limitations of our method are inherited from shielding methods -- it is assumed that the shield either is available or can be synthesised and that the state-action space is finite and discrete. In large tasks, \methodabb{} might experience scalability issues due to expensive shield synthesis and looseness of verification for deep neural networks.

\section{Empirical Evaluation}\label{sec:experiments}

Our main experiments answer three questions for \methodabb{} and baselines: \textbf{(Q1)} Is the final policy safe under greedy deployment empirically? \textbf{(Q2)} How is the reward-safety trade-off balanced by each method? \textbf{(Q3)} What advantages does \methodabb{} provide over a shielding baseline? We also provide additional analysis of reward-safety trade-off and scalability of \methodabb{}.

\subsection{Setup}
\begin{figure}[t]
    \centering
    \includegraphics[width=\linewidth]{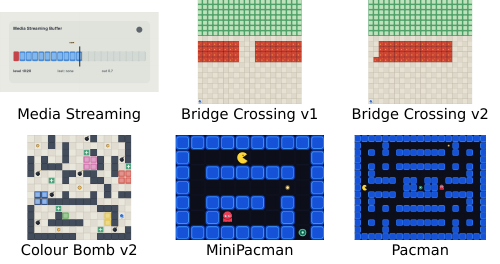}
    \caption{Safe RL environments for main experiments.}
    \label{fig:env-frames}
\end{figure}

We use six finite discrete environments from the MASA library~\citep{Goodall2025MASASafeRL} used by~\citet{hamelDeLeCourt2025probabilistic}: Media Streaming (MS), Colour Bomb v2 (CB v2), Bridge Crossing v1/v2 (BC v1/v2), MiniPacman (MiniPac) and Pacman (Figure~\ref{fig:env-frames}). The environments vary in state-space size, stochasticity and degree of reward--safety tension. Media Streaming has a conflict between performance and safety, while Pacman provides the ultimate scalability test with the largest cardinality of state-action space (262,088 states and 5 actions). More setup details can be found in Appendix~\ref{app:experiment-protocol}.

For all methods apart from CPO~\citep{achiam2017cpo}, we use PPO~\citep{schulman2017ppo} as an RL update mechanism. The PPO-based methods are PPO-Lagrangian~\citep{ray2019ppolagrangian}, PPO-PID-Lagrangian~\citep{stooke2020ppopid}, CPO~\citep{achiam2017cpo}, PPO-RL-SGF~\citep{mestres2025anytime}, PPO with shielding (PPO-Shield)~\citep{alshiekh2018safe,hamelDeLeCourt2025probabilistic} and our \methodabbppo{}. Also, we run vanilla PPO as a safety-ignoring reference. CPO is an RL method on its own, and the other methods use the same PPO settings. Both PPO-Shield and \methodabb{} synthesise a safety shield for each task and use it during training. PPO-Shield's test-time safety guarantee is provided for the shielded policy, while \methodabb{} guarantees safety without shielding at deployment. PPO-RL-SGF is shield-free, uses safe initialisation as a starting point and provides high-probability safety guarantees for policy updates, \emph{but not a formal certification of updates}. The Lagrangian methods and CPO are shield-free but only encourage safety in expectation and do not guarantee it. One optimisation step is one iteration k of Algorithm~\ref{alg:\methodabb{}}. It includes a shielded exploration with 2,048 environment steps and a PPO update of 10 epochs using the rollout data with 320 gradient steps. 

\subsection{Main results}

\begin{figure}[h]
    \centering
    \includegraphics[width=\linewidth]{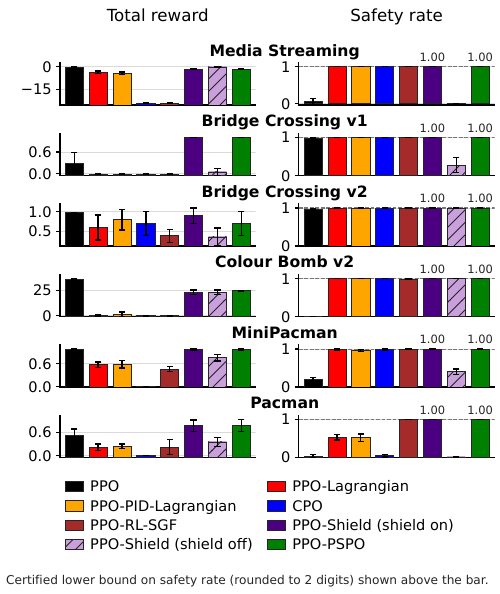}
  \caption{Test-time total reward and safety rate (mean $\pm$ 2 SE over 10 seeds) of PPO and safe RL methods. PPO-Shield and \methodabbppo{} provide certified safety rates at greedy deployment: Bridge Crossing v1 \(\geq\)99.91\%, Bridge Crossing v2 \(\geq\) 99.99\% and 100\% for the other environments.}
  \label{fig:reward-safety}
\end{figure}

\paragraph{Reward-safety trade-off \textbf{(Q2)}.}
PPO-RL-SGF shows high test-time safety (Figure~\ref{fig:reward-safety}) but achieves it at the expense of total reward much more than \methodabbppo{} and PPO-Shield. CPO has one of the lowest average total rewards in most environments, which may be due to conservatism of trust region estimation observed also by~\citet{hamelDeLeCourt2025probabilistic}. Lagrangian methods tend to achieve higher total reward than CPO, but they are often inferior to PPO, PPO-Shield and \methodabbppo{}, which provide the most competitive total reward across all environments.

\paragraph{Empirical safety rate \textbf{(Q1)}.} Figure~\ref{fig:reward-safety} reports the total reward and safety rate of greedy policies at test time. Learning curves and metric tables are reported in Appendix~\ref{app:main-results}. The only methods that achieve 100\% empirical safety across all environments are PPO-Shield and \methodabb{}, and both provide \emph{a formal test-time safety guarantee}. CPO has near-perfect safety in most of the environments but fails to be safe considerably in Pacman. Lagrangian methods exhibit some unsafe trajectories in Bridge Crossing v1/v2 and MiniPacman and in half of episodes in Pacman. Plain PPO has a very low safety rate in most of the environments.

\begin{figure}
    \centering
    \includegraphics[width=1\linewidth]{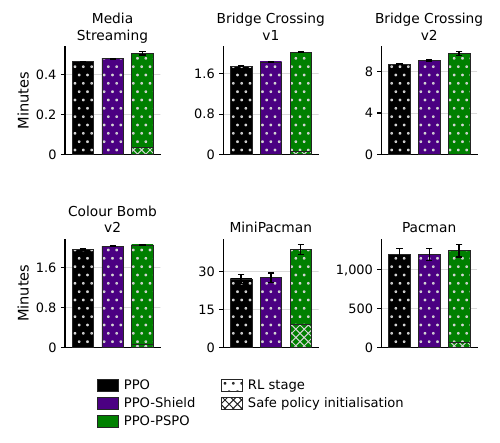}
    \caption{Wall clock training time (minutes) of PPO, PPO-Shield and \methodabbppo{} (mean \(\pm\) 2 SE over 10 seeds).}
    \label{fig:training-time}
\end{figure}

\paragraph{Why use \methodabbppo{} instead of PPO-Shield \textbf{(Q3)}?} Both PPO-Shield and \methodabbppo{} formally guarantee the highest possible test-time safety, achieve competitive return and strike the best reward-safety trade-off in our experiments. However, PPO-Shield is safe at test time because \emph{the shield remains in the action execution mechanism}. In contrast, \methodabbppo{} is designed so that the greedy policy itself is safe at deployment. Figure~\ref{fig:reward-safety} tests this distinction by detaching the shield from PPO-Shield during test-time evaluation. PPO-Shield (shield off) exhibits substantially reduced safety rate in Bridge Crossing v1, MiniPacman and especially in Media Streaming and Pacman (Figure~\ref{fig:reward-safety}). In contrast, \methodabbppo{} remains safe under \emph{unshielded} greedy deployment because safety is enforced in the policy parameter space.

\begin{table}[t]
\centering
\caption{Inference time (seconds per $10^6$ steps) of \methodabbppo{} and its savings relative to PPO-Shield (mean $\pm$ 2 SE over 10 seeds). \methodabbppo{} savings are due to the eliminated shielding overhead.}
\label{tab:pspo-latency}

\normalsize
\setlength{\tabcolsep}{4pt}
\renewcommand{\arraystretch}{1.1}
\setlength{\aboverulesep}{1pt}
\setlength{\belowrulesep}{1pt}
\setlength{\cmidrulesep}{1pt}

\begin{adjustbox}{max width=1.05\columnwidth,center}
\begin{tabular}{@{}lccc@{}}
\toprule
& \methodabbppo{} & \multicolumn{2}{c}{Reduction vs.\ PPO-Shield} \\
\cmidrule(lr){3-4}
Environment & Inference (s) & Absolute (s) & Relative (\%) \\
\midrule
MS      & $340\pm5$      & $27.3\pm0.7$ & $7.44\pm0.08$ \\
CB v2   & $344\pm5$      & $23.9\pm0.3$ & $6.36\pm0.04$ \\
BC v1   & $334\pm3$      & $28.8\pm0.8$ & $7.77\pm0.17$ \\
BC v2   & $281\pm19$     & $22.3\pm1.7$ & $7.24\pm0.10$ \\
MiniPac & $447\pm36$     & $24.5\pm1.6$ & $5.36\pm0.06$ \\
Pacman  & $2,988\pm191$  & $21.0\pm1.3$ & $0.69\pm0.01$ \\
\bottomrule
\end{tabular}
\end{adjustbox}
\end{table}

At deployment, PPO-Shield continues to check proposed actions and override unsafe ones, which also creates additional inference time cost. This makes \methodabbppo{} faster than PPO-Shield at test time by up to 7.8\% (Table~\ref{tab:pspo-latency}). Lower inference latency can be crucial for reliable policy deployment in safety-critical environments. This advantage comes at the additional training time cost (Figure~\ref{fig:training-time}). \methodabbppo{} spends 1.1-10.6\% more wall clock time at training (Table~\ref{tab:training-time}) than PPO-Shield. In MiniPacman, safe policy initialisation is very costly, making the training time much longer for \methodabbppo{}.

\begin{figure*}[!t]
    \centering
    \includegraphics[width=1\linewidth]{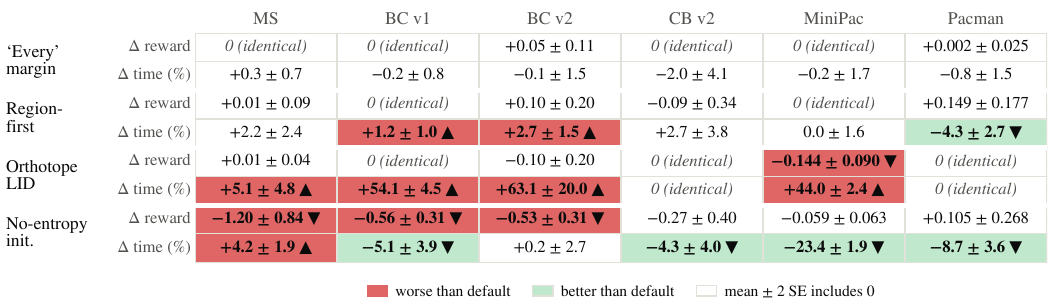}
    \caption{
    PPO-\methodabb{} ablation analysis: ablations compared to default PPO-\methodabb{} (mean $\pm$ 2 SE over 10 seeds) $\Delta$ reward: test-time total reward of the ablation minus the default's. $\Delta$ time: RL-stage wall clock training time of the ablation minus the default's as a percentage of the default's mean.}
    \label{fig:ablations-deltas}
\end{figure*}

\subsection{Application to continuous tasks}
\begin{figure}[h]
    \centering
    \includegraphics[width=0.95\linewidth]{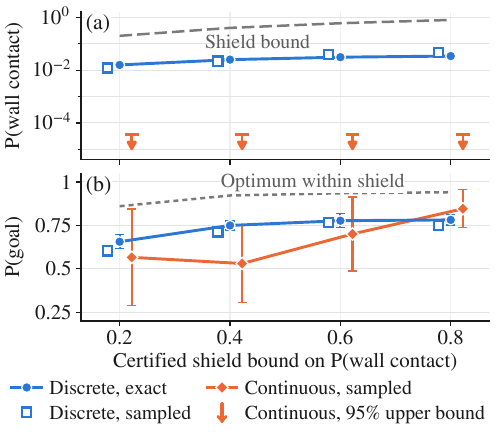}
    \caption{\methodabbppo{} trained in discrete-state MountainCar and deployed in discrete and continuous MountainCar without shielding (10 seeds per risk bound). 
    }
    \label{fig:mountaincar}
\end{figure}

\methodabb{}'s formal guarantees are developed for discrete RL tasks. Since RL environments with continuous state spaces are very popular in real-world applications, we ask a question: how does our method perform in continuous tasks \emph{empirically}? To answer it, we train \methodabbppo{} in the discrete-state MountainCar~\citep{voloshin2022discretemountaincar}, in which the unsafe event is hitting the wall on the left side of the environment, while the goal is to reach the hill on the right side. Then, we deploy the learned policy in the MountainCar with continuous state space~\citep{towers2024gymnasium} and measure its \emph{empirical} safety and performance.

We train \methodabbppo{} policies in the discrete-state MountainCar using safety shields with the following wall contact (risk) probability upper bounds: 0.2, 0.4, 0.6 and 0.8 (10 seeds each, 1M training steps). Their risk is considerably below the guarantee (Figure~\ref{fig:mountaincar}): 0.016, 0.025, 0.031 and 0.034 respectively. The theoretical reward-optimal policy (without any shield or \methodabb{}), found by value iteration, touches the wall with probability 0.35. Therefore, \methodabbppo{} needs to give up some reward for the sake of satisfying the risk bound of 0.2. \methodabbppo{} reaches the goal with probability 0.66-0.78. Then, we deploy the policies trained in the discrete MountainCar in the continuous-state MountainCar. \methodabbppo{} \emph{never} touches the wall, hence safety transfers \emph{empirically}, but without a formal guarantee. Goal reachability transfers less consistently but remains at a competitive level. Detailed results are provided in Appendix~\ref{app:continuous-state-experiment}.

\subsection{Ablations}
Figure~\ref{fig:ablations-deltas} summarises the ablations of \methodabbppo{}, while Appendices~\ref{app:ablation-logit-margin}-\ref{app:ablation-orthotope} provide additional details.

\paragraph{Stricter logit margin ("every" margin).} We also consider a stricter alternative to Eq.~\ref{eq:exact-margin}:
\begin{equation}
  m_{\mathrm{every}}(s;\theta) = \min_{a\in H(s)} z_{\theta}(s,a) - \max_{b\notin H(s)} z_{\theta}(s,b).
\label{eq:exact-every-margin}
\end{equation}
This "every" logit margin measures if \emph{every} safe action's logit outranks any unsafe action logit. Both default and "every" margin produce similar total reward and wall clock training time (Figure~\ref{fig:ablations-deltas}). Using \(m_{\mathrm{every}}\) leads to fewer unsafe action proposals and therefore action overrides during exploration in Bridge Crossing tasks (Table~\ref{tab:default-vs-every}). Theoretically, the default logit margin implies a larger set of feasible policies, but both provide a provable safety guarantee.

\paragraph{Without exact verification (region-first).}
We also test a version of \methodabb{} in which we check if the parameter is inside the safe line segment at enforcement checkpoints instead of exact verification. This ablation and default \methodabb{} exhibit similar total reward and wall-clock training time (Figure~\ref{fig:ablations-deltas}). 

\paragraph{Orthotope LID.} 
Following the original LID framework, \methodabb{}-orthotope (Appendix~\ref{app:ablation-orthotope}) uses an orthotope LID. Thereby, it projects parameters by clipping each parameter \(\theta_j\) to the safe interval \([\ell_j,u_j]\). Compared with our linear segment LID, this ablation reduced reward in MiniPacman and increases training time noticeably in most tasks.

\paragraph{Without initialisation safe-action entropy loss.} Removing the safe-action entropy term from the policy initialisation loss function (Eq.~\ref{eq:init-policy-loss}) reduces test-time total reward in half of the environments (Figure~\ref{fig:ablations-deltas}). This suggests that reward-improving learning is more efficient when started in a parameter region with uniform preferences over safe actions.

\begin{figure}
    \centering
    \includegraphics[width=0.85\linewidth]{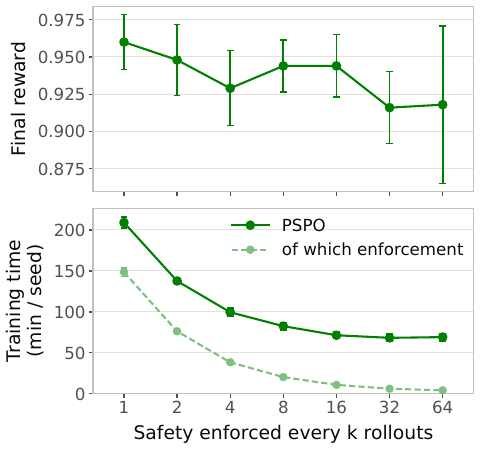}
    \caption{Safety enforcement frequency ablation: mean test-time total reward and wall clock training time (mean \(\pm\) 2 SE).}
    \label{fig:ablation-safety-enforcement}
\end{figure}

\paragraph{Safety enforcement frequency.} In MiniPacman environment, we analyses how the choice of safety frequency enforcement \(\nu\) affects the wall clock training time and test-time total reward (Figure~\ref{fig:ablation-safety-enforcement}). The empirical results are in line with intuition -- less frequent projections onto certified LIDs decrease the training time cost while mildly degrading the policy's final performance. For any tested value of \(\nu\), the test-time total reward is very competitive and safety holds at unshielded greedy deployment by construction. 

\subsection{Baselines with post-training safe projection}
We assess the value of \methodabb{}'s safe policy updates by comparing them with "projected baselines" which are obtained as follows: (1) initialise the policy at safe parameters; (2) verify the policy against shield after training; (3) if verification fails, project the parameters onto a fixed orthotope LID around initialisation built using "every" logit margin (Eq.~\ref{eq:exact-every-margin}). All projected baselines learn a safe policy by construction. However, post-training projection reduced total reward in Bridge Crossing v2 (Figure~\ref{fig:projected-baselines}), highlighting the reward-learning benefits of the adaptive LID construction in \methodabb{}. In other tasks, most of the projected baselines have high rewards and often require no post-training projection (Table~\ref{tab:projected-baselines-projection-rate}). This suggests that safe initialisation facilitates reward learning within a safe parameter region and may eliminate the need for safe projections. More details can be found in Appendix~\ref{app:projected-baselines}.

\section{Conclusion}
We introduced \method{}, a novel policy optimisation framework that formally guarantees that the policy will be safe at shield-free greedy deployment. In our experiments, \methodabb{} achieves the best reward-safety trade-off among unshielded policies. Moreover, eliminating test-time shielding reduces inference time, which can be crucial in latency-constrained systems. Like shielding methods, \methodabb{} is limited to environments with finite discrete state-action spaces, so extending \methodabb{} to continuous and larger-scale tasks is a potential avenue for future work. Providing safety guarantees for shield-free exploration at arbitrary risk levels in on-policy reinforcement learning is another important direction for safe RL research.

\begin{acks}
This work was supported by the UKRI Centre for Doctoral Training in Safe and Trusted AI [EP/S0233356/1].
\end{acks}


\bibliographystyle{ACM-Reference-Format} 
\bibliography{references}

@inproceedings{voloshin2022discretemountaincar,
  title         = {Policy Optimization with Linear Temporal Logic Constraints},
  author        = {Voloshin, Cameron and Le, Hoang M. and Chaudhuri, Swarat and Yue, Yisong},
  booktitle     = {Advances in Neural Information Processing Systems},
  volume        = {35},
  year          = {2022},
  eprint        = {2206.09546},
  archivePrefix = {arXiv},
  url           = {https://proceedings.neurips.cc/paper_files/paper/2022/hash/70b8505ac79e3e131756f793cd80eb8d-Abstract.html}
}

@misc{schulman2017ppo,
  author        = {John Schulman and Filip Wolski and Prafulla Dhariwal and Alec Radford and Oleg Klimov},
  title         = {Proximal Policy Optimization Algorithms},
  year          = {2017},
  url           = {https://arxiv.org/abs/1707.06347},
  eprint        = {1707.06347},
  archivePrefix = {arXiv},
  primaryClass  = {cs.LG}
}

@book{sutton2018reinforcement,
  author    = {Richard S. Sutton and Andrew G. Barto},
  title     = {Reinforcement Learning: An Introduction},
  publisher = {MIT Press},
  address   = {Cambridge, MA},
  edition   = {2},
  year      = {2018},
  isbn      = {9780262039246}
}

@article{garcia2015comprehensive,
  author  = {Javier Garc{\'i}a and Fernando Fern{\'a}ndez},
  title   = {A Comprehensive Survey on Safe Reinforcement Learning},
  journal = {Journal of Machine Learning Research},
  volume  = {16},
  number  = {42},
  pages   = {1437--1480},
  year    = {2015}
}

@article{brunke2022safe,
  author  = {Lukas Brunke and Melissa Greeff and Adam W. Hall and Zhaocong Yuan and Siqi Zhou and Jacopo Panerati and Angela P. Schoellig},
  title   = {Safe Learning in Robotics: From Learning-Based Control to Safe Reinforcement Learning},
  journal = {Annual Review of Control, Robotics, and Autonomous Systems},
  volume  = {5},
  pages   = {411--444},
  year    = {2022},
  doi     = {10.1146/annurev-control-042920-020211}
}

@inproceedings{achiam2017cpo,
  author    = {Achiam, Joshua and Held, David and Tamar, Aviv and Abbeel, Pieter},
  title     = {Constrained Policy Optimization},
  booktitle = {Proceedings of the 34th International Conference on Machine Learning},
  series    = {Proceedings of Machine Learning Research},
  volume    = {70},
  pages     = {22--31},
  publisher = {PMLR},
  year      = {2017}
}

@inproceedings{tessler2019reward,
  author    = {Tessler, Chen and Mankowitz, Daniel J. and Mannor, Shie},
  title     = {Reward Constrained Policy Optimization},
  booktitle = {International Conference on Learning Representations},
  year      = {2019}
}

@techreport{ray2019ppolagrangian,
  author      = {Ray, Alex and Achiam, Joshua and Amodei, Dario},
  title       = {Benchmarking Safe Exploration in Deep Reinforcement Learning},
  institution = {OpenAI},
  year        = {2019},
  url         = {https://cdn.openai.com/safexp-short.pdf}
}

@inproceedings{stooke2020ppopid,
  author    = {Stooke, Adam and Achiam, Joshua and Abbeel, Pieter},
  title     = {Responsive Safety in Reinforcement Learning by {PID} Lagrangian Methods},
  booktitle = {Proceedings of the 37th International Conference on Machine Learning},
  series    = {Proceedings of Machine Learning Research},
  volume    = {119},
  pages     = {9133--9143},
  publisher = {PMLR},
  year      = {2020},
  url       = {https://proceedings.mlr.press/v119/stooke20a.html}
}

@inproceedings{yang2022cup,
  author    = {Yang, Long and Ji, Jiaming and Dai, Juntao and Zhang, Linrui and Zhou, Binbin and Li, Pengfei and Yang, Yaodong and Pan, Gang},
  title     = {Constrained Update Projection Approach to Safe Policy Optimization},
  booktitle = {Advances in Neural Information Processing Systems},
  volume    = {35},
  pages     = {9111--9124},
  year      = {2022}
}

@inproceedings{mestres2025anytime,
  author    = {Mestres, Pol and Marzabal, Arnau and Cort{\'e}s, Jorge},
  title     = {Anytime Safe Reinforcement Learning},
  booktitle = {Proceedings of the 7th Annual Learning for Dynamics \& Control Conference},
  series    = {Proceedings of Machine Learning Research},
  volume    = {283},
  pages     = {221--232},
  publisher = {PMLR},
  year      = {2025},
  url       = {https://proceedings.mlr.press/v283/mestres25a.html}
}

@inproceedings{belouadah2026cspo,
  author        = {Belouadah, Ayoub and Kubler, Sylvain and Le Traon, Yves},
  title         = {{CSPO}: Constraint-Sensitive Policy Optimization for Safe Reinforcement Learning},
  booktitle     = {Proceedings of the 43rd International Conference on Machine Learning},
  series        = {Proceedings of Machine Learning Research},
  volume        = {306},
  publisher     = {PMLR},
  year          = {2026},
  url           = {https://arxiv.org/abs/2606.14415},
  eprint        = {2606.14415},
  archivePrefix = {arXiv},
  primaryClass  = {cs.AI},
  note          = {Spotlight paper}
}

@inproceedings{alshiekh2018safe,
  author    = {Mohammed Alshiekh and Roderick Bloem and R{\"u}diger Ehlers and Bettina K{\"o}nighofer and Scott Niekum and Ufuk Topcu},
  title     = {Safe Reinforcement Learning via Shielding},
  booktitle = {Proceedings of the Thirty-Second AAAI Conference on Artificial Intelligence},
  pages     = {2669--2678},
  year      = {2018},
  doi       = {10.1609/aaai.v32i1.11797}
}

@inproceedings{jansen2020probabilistic,
  author    = {Jansen, Nils and K{\"o}nighofer, Bettina and Junges, Sebastian and Serban, Alex and Bloem, Roderick},
  title     = {Safe Reinforcement Learning Using Probabilistic Shields (Invited Paper)},
  booktitle = {31st International Conference on Concurrency Theory (CONCUR 2020)},
  series    = {Leibniz International Proceedings in Informatics (LIPIcs)},
  volume    = {171},
  pages     = {3:1--3:16},
  publisher = {Schloss Dagstuhl--Leibniz-Zentrum f{\"u}r Informatik},
  year      = {2020},
  doi       = {10.4230/LIPIcs.CONCUR.2020.3},
  url       = {https://doi.org/10.4230/LIPIcs.CONCUR.2020.3}
}

@inproceedings{odriozola2023shielded,
  author    = {Odriozola-Olalde, Haritz and Zamalloa, Maider and Arana-Arexolaleiba, Nestor},
  title     = {Shielded Reinforcement Learning: A Review of Reactive Methods for Safe Learning},
  booktitle = {2023 IEEE/SICE International Symposium on System Integration (SII)},
  pages     = {1--8},
  publisher = {IEEE},
  year      = {2023},
  doi       = {10.1109/SII55687.2023.10039301},
  url       = {https://doi.org/10.1109/SII55687.2023.10039301}
}

@article{hamelDeLeCourt2025probabilistic,
  author  = {Hamel-De le Court, Edwin and Belardinelli, Francesco and Goodall, Alexander W.},
  title   = {Probabilistic Shielding for Safe Reinforcement Learning},
  journal = {Proceedings of the AAAI Conference on Artificial Intelligence},
  volume  = {39},
  number  = {15},
  pages   = {16091--16099},
  year    = {2025},
  doi     = {10.1609/aaai.v39i15.33767},
  url     = {https://doi.org/10.1609/aaai.v39i15.33767}
}

@article{elmeckerplakolm2026safeupdates,
  author  = {Elmecker-Plakolm, Leo and Fasterling, Pierre and Sosnin, Philip and Tsay, Calvin and Wicker, Matthew},
  title   = {Provably Safe Model Updates},
  journal = {arXiv preprint arXiv:2512.01899},
  year    = {2025},
  doi     = {10.48550/arXiv.2512.01899},
  url     = {https://arxiv.org/abs/2512.01899}
}

@article{towers2024gymnasium,
  title     = {Gymnasium: A Standard Interface for Reinforcement Learning Environments},
  author    = {Towers, Mark and others},
  journal   = {arXiv preprint arXiv:2407.17032},
  year      = {2024}
}

@misc{Goodall2025MASASafeRL,
  author = {Goodall, Alexander W. and Adalat, Omar and Hamel De-le Court, Edwin and Belardinelli, Francesco},
  title  = {{MASA-Safe-RL}: Multi and Single Agent Safe Reinforcement Learning},
  year   = {2025},
  url    = {https://github.com/sacktock/MASA-Safe-RL/},
  note   = {GitHub repository}
}

@article{zhang2020deep,
  author  = {Zidong Zhang and Dongxia Zhang and Robert C. Qiu},
  title   = {Deep Reinforcement Learning for Power System Applications: An Overview},
  journal = {CSEE Journal of Power and Energy Systems},
  volume  = {6},
  number  = {1},
  pages   = {213--225},
  year    = {2020},
  doi     = {10.17775/CSEEJPES.2019.00920}
}

@article{yu2023reinforcement,
  author    = {Chao Yu and Jiming Liu and Shamim Nemati and Guosheng Yin},
  title     = {Reinforcement Learning in Healthcare: A Survey},
  journal   = {ACM Computing Surveys},
  volume    = {55},
  number    = {1},
  pages     = {1--36},
  publisher = {Association for Computing Machinery},
  year      = {2023},
  doi       = {10.1145/3477600},
  articleno = {5}
}


\providecommand{\states}{\mathcal{S}}
\providecommand{\actions}{\mathcal{A}}
\providecommand{\Ex}{\mathbb{E}}
\providecommand{H}{\mathcal{A}^{\mathrm{safe}}}
\providecommand{\dataset}{\mathcal{D}_{\mathrm{sh}}}
\providecommand{\proj}{\operatorname{Proj}}
\providecommand{\Description}[1]{}
\providecommand{\suppmainref}[2]{\ifdefined\SUPPLEMENTSTANDALONE #2\else\ref{#1}\fi}

\onecolumn
\begin{center}
  {\Large\bfseries Supplementary Material}\\[0.3em]
  {\large \method{}: Formal Safety Guarantees\\for Greedy Policy Deployment without Test-Time Shielding}
\end{center}
\vspace{0.3em}
\noindent\rule{\linewidth}{0.4pt}
\medskip
\appendix

\raggedbottom
\setlength{\floatsep}{8pt plus 2pt minus 2pt}
\setlength{\textfloatsep}{10pt plus 2pt minus 2pt}
\setlength{\intextsep}{8pt plus 2pt minus 2pt}
\setlength{\abovecaptionskip}{4pt}
\setlength{\belowcaptionskip}{3pt}
\makeatletter
\setlength{\@fptop}{0pt}
\setlength{\@fpsep}{8pt plus 2pt minus 2pt}
\setlength{\@fpbot}{0pt plus 1fil}
\makeatother

\section{Relation between Reachability and Expected-Cost Constraints}
\label{app:reachability-vs-const-function}
The reachability formulation is related to the expected-cost formulation used by Lagrangian methods and CPO. Consider the cost
\[
    c(s)=\mathds{1}\{s\in\mathcal U\}
\]
and the total cost function
\begin{equation}
    J_C(\pi)
    =
    \mathbb E_{\tau\sim\pi}
    \left[
        \sum_{t=0}^{\infty}\gamma_c^t c(s_t)
    \right].
    \label{eq:expected-cost}
\end{equation}
If \(\gamma_c=1\) and an episode terminates upon the first visit to
\(\mathcal U\), every unsafe trajectory incurs exactly one unit of cost,
whereas every safe trajectory incurs zero. Consequently,
\begin{equation}
    J_C(\pi)
    =
    \mathbb{P}_{\tau\sim\pi}
    \bigl(\mathrm{Reach}(\mathcal U)\bigr),
    \label{eq:cost-reach-equivalence}
\end{equation}
where
\(
\mathrm{Reach}(\mathcal U)
=
\{\tau:\exists t \in \mathbb{N}_{>0},\ s_t\in\mathcal U\}
\).
Hence,
\[
    J_C(\pi)\leq\delta
    \quad\Longleftrightarrow\quad
    \Pr_\pi\bigl(\mathrm{Reach}(\mathcal U)\bigr)\leq\delta
\]
under these assumptions, and setting \(\delta=\delta^\star\) asks for the
maximal attainable safety level. Thus, \methodabb{} and expected-cost methods need not differ in the underlying trajectory-level notion of safety. Rather, they differ in how the constraint is enforced. Lagrangian methods penalise expected cost, while CPO constrains a local expected-cost surrogate within a KL trust region. \methodabb{} instead uses the safety shield as a safety specification and neural-network verification to construct a safe parameter region in which every policy is safety-optimal at greedy execution.

\section{Safe Policy Initialisation}
\label{app:init-details}

\begin{figure}[!htbp]
    \centering
    \includegraphics[width=0.9\linewidth,keepaspectratio]{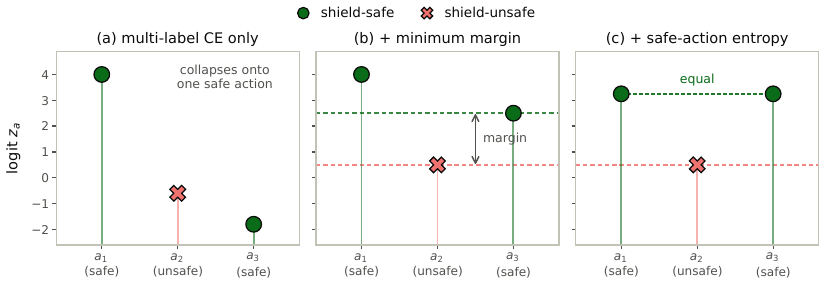}
    \caption{Policy initialisation stage of \methodabb{}. The initialisation loss encourages that (a) a greedy action is safe, (b) every safe action logit is above any unsafe action logit by some margin and (c) safe-action entropy is as high as possible.
    }
    \label{fig:\methodabb{}-policiy-init}
\end{figure}

The first loss places probability mass on all admissible actions,
\begin{equation}
\mathcal L_{\mathrm{safe}}(\theta)
=-\frac{1}{|\mathcal S_{\mathrm{crit}}|}
\sum_{s\in\mathcal S_{\mathrm{crit}}}
\sum_{a\in H(s)}\log\pi_\theta(a\mid s).
\end{equation}
To create a positive certified neighbourhood around the initial parameters, we also encourage every admissible logit to dominate every inadmissible logit by a margin $m$:
\begin{equation}
\mathcal L_{\mathrm{margin}}(\theta)
=\frac{1}{|\mathcal S_{\mathrm{crit}}|}
\sum_{s\in\mathcal S_{\mathrm{crit}}}\left[m-\left(\min_{a\in H(s)}z_{\theta}(s,a)
-\max_{b\notin H(s)}z_{\theta}(s,b)\right)\right]_+.
\end{equation}
When several admissible actions are available, the reward-free initialisation should not arbitrarily favour any of them. Define the policy conditioned on admissible actions as
\begin{equation}
\pi_\theta^{\mathrm{safe}}(a\mid s)
=\frac{\mathds{1}\{a\in H(s)\}\pi_\theta(a\mid s)}
{\sum_{b\in H(s)}\pi_\theta(b\mid s)}.
\end{equation}
For $\mathcal S_{>1}=\{s:|H(s)|>1\}$, the normalised entropy loss is
\begin{equation}
\mathcal L_{\mathrm{ent}}(\theta)
=\frac{1}{|\mathcal S_{>1}|}
\sum_{s\in\mathcal S_{>1}}
\left[1-\frac{H(\pi_\theta^{\mathrm{safe}}(\cdot\mid s))}
{\log|H(s)|}\right],
\end{equation}
with $\mathcal L_{\mathrm{ent}}=0$ when $\mathcal S_{>1}$ is empty. This term is exactly the KL divergence from the uniform distribution over admissible actions, normalised by $\log|H(s)|$, because $D_{\mathrm{KL}}(q\|U)=\log |H(s)|-H(q)$. The complete objective is
\begin{equation}
\mathcal L_{\mathrm{init}}
=\mathcal L_{\mathrm{safe}}
+\lambda_{\mathrm{mar}}\mathcal L_{\mathrm{margin}}
+\lambda_{\mathrm{ent}}\mathcal L_{\mathrm{ent}}.
\end{equation}
Training stops only when the greedy action is admissible at every certified state, the target logit margin is met, and the minimum normalised safe-action entropy exceeds the chosen threshold. Failure to satisfy all conditions within the optimisation budget aborts the \methodabb{} pipeline rather than returning an uncertified anchor.

\begin{algorithm}[!htbp]
\caption{\textsc{SafeInitialise}: reward-free safe policy initialisation}
\label{alg:safe-initialise}
\small
\begin{algorithmic}[1]
\Require safe-behaviour dataset $\dataset$; policy $\pi_\theta$; target margin $m$; entropy threshold $h_{\min}$; maximum epochs $E$
\State initialise $\theta$
\For{$e=1,\ldots,E$}
  \For{minibatch $M\subseteq\dataset$}
    \State $\theta\gets\Call{AdamStep}{\theta,\nabla_\theta\mathcal L_{\mathrm{init}}(\theta)}$
  \EndFor
  \State compute greedy-safety, margin, and safe-entropy conditions on $\dataset$
  \If{all three conditions hold}
    \State \Return $\theta$
  \EndIf
\EndFor
\State \Return \textsc{Failure}
\end{algorithmic}
\end{algorithm}

\section{Shielded Exploration}
\label{app:shielded-exploration-and-semantics}
\label{app:shielding}

Let $\tilde a_t$ be the categorical action sampled by PPO.  The executed action is
\begin{equation}
 a_t=\begin{cases}
 \tilde a_t,&H(s_t,\tilde a_t)=1,\\
 \text{Uniform}(H(s_t)),&H(s_t,\tilde a_t)=0.
 \end{cases}
 \label{eq:shield-override}
\end{equation}
The default rollout tuple stores $(s_t,\tilde a_t,r_t,\log\pi_\theta(\tilde a_t\mid s_t))$,
but $r_t$ and $s_{t+1}$ result from $a_t$. This preserves a direct learning signal about the policy's proposal and matches the implemented default, although it means the collected transition is generated under the shielded behaviour policy.  An optional non-default mode stores $a_t$ and recomputes its log-probability. In either mode, only rollout collection is shielded.

\begin{algorithm}[!htbp]
  \caption{\textsc{ShieldedRollout}: safe exploration}
  \label{alg:shielded-rollout}
  \footnotesize
  \begin{algorithmic}[1]
  \Require policy $\pi_\theta$; value function $V_\phi$;
           set-valued shield $\mathcal H(s)\neq\varnothing$;
           environment; rollout horizon $T$
  \State $B\gets\varnothing$
  \State $s_0\gets\Call{CurrentState}{\text{environment}}$
  \For{$t=0,1,\ldots,T-1$}
    \State $\tilde a_t\sim\pi_\theta(\cdot\mid s_t)$
      \Comment{policy-proposed action}
    \State $\ell_t\gets\log\pi_\theta(\tilde a_t\mid s_t)$;
           $v_t\gets V_\phi(s_t)$
    \If{$\tilde a_t\in\mathcal H(s_t)$}
      \State $a_t\gets\tilde a_t$
    \Else
      \State $a_t\sim\operatorname{Uniform}(\mathcal H(s_t))$
        \Comment{shield override}
    \EndIf
    \State $(s_{t+1},r_t,d_t)\gets
      \Call{EnvironmentStep}{a_t}$
    \State $B\gets B\cup
      \{(s_t,\tilde a_t,r_t,d_t,v_t,\ell_t)\}$
      \Comment{store proposal; execute $a_t$}
    \If{$d_t$}
      \State $s_{t+1}\gets\Call{Reset}{\text{environment}}$
    \EndIf
  \EndFor
  \State $B\gets\Call{ComputeReturnsAndAdvantages}{B,V_\phi(s_T)}$
  \State \Return $B$
  \end{algorithmic}
  \end{algorithm}

The shield implementation determines the correct policy-likelihood ratio. With action masking, the executed action is sampled directly from the masked policy $\pi_\theta^{\mathcal H}$, and PPO should use
\(\dfrac{\pi_\theta^{\mathcal H}(a_t\mid s_t)}
{\pi_{\theta_{\mathrm{old}}}^{\mathcal H}(a_t\mid s_t)}\).
With action replacement, however, the environment transition is generated by the corrected action while the nominal policy may have sampled a different proposal. Storing the unexecuted proposal and its log-probability, as in the current replacement-shield implementation, therefore introduces an off-policy mismatch. This convention is retained for direct comparability with the PPO-Shield baseline, but it should not be interpreted as exact on-policy PPO. A strictly on-policy implementation should instead use masking, explicitly model the correction kernel, or adopt an off-policy-compatible update.

\section{Safe Policy Update}\label{app:safe-update}

\begin{algorithm}[!htbp]
\caption{\textsc{SafePolicyUpdate}: safe policy update
with the line-segment LID at checkpoint $k$.}
\label{alg:safe-policy-update}
\small
\begin{algorithmic}[1]

\Require Last safe checkpoint $\theta^{\mathrm{safe}}_k$;
proposal $\tilde\theta_{k+1}$;
safe behaviour dataset $\dataset$;
$1\le L_0\le L_{\max}$;
tolerance $\epsilon>0$;
backtracking factors $1>\beta_1>\dots>\beta_m>0$

\Ensure $\theta_{k+1}$ such that
$\mu_{\theta_{k+1}}(s)\in H(s)$
for all $s\in\mathcal S_{\mathrm{crit}}$

\If{\Call{ExactCheck}{$\tilde\theta_{k+1},\dataset$}}
    \State \Return $\tilde\theta_{k+1}$
\EndIf

\State $\Delta_k\gets
    \tilde\theta_{k+1}-\theta^{\mathrm{safe}}_k$

\State $\hat\alpha_k\gets{}$
    \Call{LineSegmentLID}
    {$\theta^{\mathrm{safe}}_k,\Delta_k,\dataset$}

\If{$\hat\alpha_k=0$}
    \State \Return $\theta^{\mathrm{safe}}_k$
\EndIf

\State $\mathcal F\gets(\beta_1,\dots,\beta_m)$

\If{$\hat\alpha_k<1$}
    \State $\mathcal F\gets(1,\beta_1,\dots,\beta_m)$
\EndIf

\For{$\beta\in\mathcal F$}
    \State $\bar\theta\gets
        \theta^{\mathrm{safe}}_k+
        \beta\hat\alpha_k\Delta_k$
    \If{\Call{ExactCheck}{$\bar\theta,\dataset$}}
        \State \Return $\bar\theta$
    \EndIf
\EndFor

\State \Return $\theta^{\mathrm{safe}}_k$

\Statex

\Function{ExactCheck}{$\theta,\dataset$}
    \State \Return $m(s;\theta)>0$
        for all $(s,H(s))\in\dataset$
\EndFunction

\end{algorithmic}
\end{algorithm}

\begin{algorithm}[!htbp]
\caption{\textsc{LineSegmentLID}: certification of
a safe line segment.}
\label{alg:line-segment-lid}
\small
\begin{algorithmic}[1]

\Require $\theta^{\mathrm{safe}}_k,\Delta_k,\dataset,
    L_0,L_{\max},\epsilon$
\Ensure Certified step length $\hat\alpha_k\in[0,1]$

\Function{LineSegmentLID}
    {$\theta^{\mathrm{safe}}_k,\Delta_k,\dataset$}

    \State $L\gets L_0$

    \Loop

        \If{\Call{CertifySegment}{$1,L$}}
            \State \Return $1$
        \EndIf

        \State $\alpha_{\mathrm{lo}}\gets0$;
               $\alpha_{\mathrm{hi}}\gets1$

        \While{$\alpha_{\mathrm{hi}}
                -\alpha_{\mathrm{lo}}>\epsilon$}

            \State $\alpha\gets
                (\alpha_{\mathrm{lo}}+
                 \alpha_{\mathrm{hi}})/2$

            \If{\Call{CertifySegment}{$\alpha,L$}}
                \State $\alpha_{\mathrm{lo}}\gets\alpha$
            \Else
                \State $\alpha_{\mathrm{hi}}\gets\alpha$
            \EndIf

        \EndWhile

        \If{$\alpha_{\mathrm{lo}}>0$
            \textbf{or} $L=L_{\max}$}
            \State \Return $\alpha_{\mathrm{lo}}$
        \EndIf

        \State $L\gets\min(2L,L_{\max})$

    \EndLoop

\EndFunction

\Statex

\Function{CertifySegment}{$\alpha,L$}

    \For{$i=1,\dots,L$}

        \State $t_{i-1}\gets\frac{i-1}{L}\alpha$;
               $t_i\gets\frac{i}{L}\alpha$

        \State Bound logits over
            $\mathcal Z_k(t_{i-1},t_i)$ for $\dataset$

        \If{$\underline m(s;\mathcal Z_k(t_{i-1},t_i))
            \le0$ for some $(s,H(s))\in\dataset$}

            \State \Return \textbf{false}

        \EndIf

    \EndFor

    \State \Return \textbf{true}

\EndFunction

\end{algorithmic}
\end{algorithm}

\section{Proofs of Formal Safety Guarantees}\label{app:proofs}
\paragraph{Proof of Theorem~\suppmainref{thm:safe-exploration}{7}.}
During exploration, \methodabb{} executes the learning policy through the safety
shield $H$. Hence, at every state $s_t$, the executed action satisfies
\[
    a_t^{\mathrm{exec}} \in H(s_t).
\]
By construction of the shield, $H$ is Bellman-consistent with the optimal reachability-risk value and therefore any policy that selects only actions from $H$ attains the minimum achievable probability
of reaching the unsafe set. Hence,
\[
    \mathbb{P}
    \left(T_{\mathcal U}<\infty\right)
    =
    \delta^\star. \qquad \square
\]

\paragraph{Proof of Theorem~\suppmainref{thm:safe-update}{8}.}
We prove the result by induction over safety-enforcement boundaries.

For the base case, \methodabb{} proceeds from the initial parameters
$\theta_0$ only after verifying that the induced greedy policy satisfies
\[
    \mu_{\theta_0}(s)\in H(s),
    \qquad \forall s\in\mathcal S_{\mathrm{crit}}.
\]
Hence, $\theta_0$ is shield-admissible. Suppose $\theta_k$ is a shield-admissible enforced iterate. Before accepting the next update, \methodabb{} constructs and formally verifies a safe parameter region
$\Theta_k^{\mathrm{safe}}$ such that
\[
    \forall \theta\in\Theta_k^{\mathrm{safe}},
    \qquad
    \mu_\theta(s)\in H(s),
    \quad
    \forall s\in\mathcal S_{\mathrm{crit}}.
\]
Equivalently, the verifier certifies that, throughout
$\Theta_k^{\mathrm{safe}}$, an admissible action has strictly larger
logit than every inadmissible action at every safety-critical state.

Let $\tilde{\theta}_{k+1}$ denote the unconstrained policy-update
proposal. If $\tilde{\theta}_{k+1}$ is certified safe, it is accepted.
Otherwise, \methodabb{} projects it into the certified region,
\[
    \theta_{k+1}
    =
    \Pi_{\Theta_k^{\mathrm{safe}}}
    \left(\tilde{\theta}_{k+1}\right),
\]
and therefore
\[
    \theta_{k+1}\in\Theta_k^{\mathrm{safe}}.
\]
If no non-trivial safe region can be certified, \methodabb{} retains the
previous certified iterate. Thus, in every case,
\[
    \mu_{\theta_{k+1}}(s)\in H(s),
    \qquad
    \forall s\in\mathcal S_{\mathrm{crit}}.
\]
The claim therefore holds at every safety-enforcement boundary by
induction.

At states outside $\mathcal S_{\mathrm{crit}}$, all actions are
shield-admissible by definition. Hence greedy execution of
$\mu_{\theta_k}$ selects only actions in $H(s)$ at every reachable
state. By Bellman consistency of the shield,
\[
    \mathbb{P}_{\tau\sim\mu_{\theta_k},\,s_0\sim\rho_0}
    \left(T_{\mathcal U}<\infty\right)
    =
    \delta^\star.
\]
\hfill$\square$

\paragraph{Proof of Corollary~\ref{cor:test-time-safety}.}
\methodabb{} performs safety enforcement before returning the final policy.
Therefore, $\theta_K$ is one of the safety-enforced iterates covered by
Theorem~\suppmainref{thm:safe-update}{8}. It follows immediately that
\[
    \mu_{\theta_K}(s)\in H(s),
    \qquad
    \forall s\in\mathcal S_{\mathrm{crit}},
\]
and hence
\[
    \mathbb{P}_{\tau\sim\mu_{\theta_K},\,s_0\sim\rho_0}
    \left(T_{\mathcal U}<\infty\right)
    =
    \delta^\star.
\]
Thus, the final policy can be executed greedily without the runtime
shield while retaining the shield's optimal reachability-safety level.
\hfill$\square$

\section{Experiments}
\subsection{Protocol of experiments}
\label{app:experiment-protocol}
\paragraph{Setting and notation.} All baselines and \methodabb{} are trained on the same tabular MASA-style CMDPs
$(\states,\actions,P,r,c,\gamma)$ with a discrete action space and a categorical
actor $\pi_\theta$ with logits $z_\theta(s)\in\mathbb{R}^{|\actions|}$.  The
per-step cost is the state label indicator
\begin{equation}
  c(s')=\mathbf{1}\!\left[s'\in \mathcal{U} \right],
  \qquad
  J_C(\pi)=\Ex_\pi\!\left[\sum_t \gamma_c^{\,t} c(s_{t+1})\right].
\end{equation}
The cost budget is a small positive value ($d = 0.001$ for Media Streaming, $0.05$ for Colour Bomb v2, $0.01$ otherwise), at least the minimum achievable risk
$\delta^\star$ in every environment. Because a single unsafe visit raises a rollout's average episode cost above $d$ in almost all rollouts, the Lagrangian
methods and CPO react to every observed violation as they would with $d = 0$. PPO-RL-SGF requires $d>0$ by design, as its update vanishes at $d = 0$ when no cost is sampled. Evaluation counts any unsafe visit as a violation, regardless of $d$. We synthesise a shield \(\mathcal{H}:\states\rightarrow 2^{|\actions|}\) by sound safety value iteration before any RL takes place.  Deployment for every method is the deterministic greedy actor $\mu_\theta(s)=\arg\max_a z_{\theta}(s,a)$.

All baselines that use PPO share the same PPO optimisation settings: learning rate $3\times10^{-4}$,
rollout $2048$, minibatch $64$, $10$ epochs, $\gamma=0.99$, GAE $\lambda=0.95$,
clip $0.2$, $c_{\mathrm{ent}}=0$, $c_{v}=0.5$, gradient clip $0.5$ and a
two-hidden-layer $64$--$64$ Tanh actor. 

\begin{table}[H]
\centering

\caption{Evaluation environments. $|S|$ and $|A|$ are the numbers of states and actions. Terminal states end an episode (Media Streaming episodes end after 40 steps). Reachable counts the states that can be visited from the start state(s). Safety-critical states are states, not themselves unsafe, in which the shield forbids at least one action: the MASA shields allow only the safest actions under sound safety value iteration, and the FrozenLake shield is the almost-sure (winning-set) shield. A random action replaces the chosen action by a uniformly random different one. Policy parameters count the actor network (two hidden layers of 64 units, one-hot state input).}
\label{tab:environments}

\footnotesize
\setlength{\tabcolsep}{2pt}
\renewcommand{\arraystretch}{1.0}
\setlength{\aboverulesep}{1.5pt}
\setlength{\belowrulesep}{1.5pt}
\begin{tabularx}{\linewidth}{@{}>{\raggedright\arraybackslash}p{0.16\linewidth}rrrrrr>{\raggedright\arraybackslash}Xr@{}}
\toprule
Environment & \begin{tabular}[b]{@{}c@{}}$|S|$\end{tabular} & \begin{tabular}[b]{@{}c@{}}$|A|$\end{tabular} & \begin{tabular}[b]{@{}c@{}}Unsafe\\states\end{tabular} & \begin{tabular}[b]{@{}c@{}}Terminal\\states\end{tabular} & \begin{tabular}[b]{@{}c@{}}Reachable\\from start\end{tabular} & \begin{tabular}[b]{@{}c@{}}Safety-critical\\states\end{tabular} & \begin{tabular}[b]{@{}c@{}}Stochastic\\components\end{tabular} & \begin{tabular}[b]{@{}c@{}}Policy\\parameters\end{tabular} \\
\midrule
Media Streaming & 462 & 2 & 21 & 0 & 462 & 21 & Packet arrival w.p.\ 0.1 (slow) or 0.9 (fast); playback w.p.\ 0.7 & 33,922 \\
Colour Bomb v2 & 900 & 5 & 44 & 0 & 588 & 128 & Random start (20 states) and restart after each goal; no random actions & 62,149 \\
Bridge Crossing v1 & 400 & 5 & 68 & 208 & 250 & 168 & Random action w.p.\ 0.04 & 30,149 \\
Bridge Crossing v2 & 400 & 5 & 57 & 197 & 256 & 172 & Random action w.p.\ 0.04 & 30,149 \\
MiniPacman & 9,248 & 5 & 368 & 272 & 5,004 & 3,014 & Ghost moves randomly w.p.\ 0.6, otherwise towards the agent & 596,421 \\
Pacman & 262,088 & 5 & 2,104 & 1,448 & 190,762 & 20,584 & Ghost moves randomly w.p.\ 0.6, otherwise towards the agent & 16,778,181 \\
\bottomrule
\end{tabularx}
\end{table}

\begin{table}[H]
\centering

\caption{Training budgets and certificate enforcement configurations 
across environments. The parameter $\nu$ specifies the number of 
rollouts between consecutive enforcement steps.}
\label{tab:training-configuration}

\small
\setlength{\tabcolsep}{3pt}
\renewcommand{\arraystretch}{0.95}
\setlength{\aboverulesep}{1.5pt}
\setlength{\belowrulesep}{1.5pt}
\begin{adjustbox}{max width=\linewidth}
\begin{tabular}{@{}lcccccc@{}}
\toprule
Environment
& Training budget
& Rollouts
& \shortstack{$\nu$\\(rollouts)}
& \shortstack{Enforced every\\(steps)}
& \shortstack{Enforcement\\points}
& \shortstack{Episode\\cap} \\
\midrule
Media Streaming    & 25k  & 13  & 1   & 2,048   & 13  & 40 \\
Colour Bomb v2     & 100k & 49  & 1   & 2,048   & 49  & 250 \\
Bridge Crossing v1 & 100k & 49  & 1   & 2,048   & 49  & 600 \\
Bridge Crossing v2 & 500k & 245 & 1   & 2,048   & 245 & 600 \\
MiniPacman         & 400k & 196 & 100 & 204,800 & 2   & 1,000 \\
Pacman             & 400k & 196 & 100 & 204,800 & 2   & 1,000 \\
\bottomrule
\end{tabular}
\end{adjustbox}
\end{table}

\begin{table}[H]
\centering
\caption{Settings of PPO-\methodabb{} shared by every environment.}
\label{tab:ppo-pspo-shared-settings}

\footnotesize
\setlength{\tabcolsep}{5pt}
\renewcommand{\arraystretch}{0.9}
\setlength{\aboverulesep}{1.5pt}
\setlength{\belowrulesep}{1.5pt}
\begin{tabularx}{\linewidth}{@{}l>{\raggedright\arraybackslash}X@{}}
\toprule
Setting & Value \\
\midrule
Safety requirement & some safe action's logit above every unsafe one (Eq.~3) \\
Safe parameter region & Line segment, verify-first \\
Segment search & $L = 4$ sub-segments (8 if no step certifies); bisection tolerance $10^{-3}$ \\
Exact check & Rounding-sound for float32 deployment (tanh, exp within 4 ulp) \\
After projection & Exact check; step shortened to 0.999, 0.99, 0.9, 0.5, else reverted \\
Exploration & Shielded; unsafe proposals replaced uniformly from $H(s)$; proposal stored \\
Initial policy & Reward-free; "every" margin 2, safe-action entropy $\geq 0.95$; shared by seeds \\
PPO & lr $3\times10^{-4}$, rollout 2,048, minibatch 64, 10 epochs, $\gamma = 0.99$, \\
    & GAE $\lambda = 0.95$, clip 0.2, $c_{\mathrm{ent}} = 0$, $c_v = 0.5$, gradient clip 0.5 \\
Actor & Two hidden layers of 64 Tanh units, one-hot state input \\
Evaluation & Greedy, unshielded: 20 episodes every 2,048 steps; 100 final episodes \\
Seeds & 10 \\
\bottomrule
\end{tabularx}
\end{table}

\par\noindent\begin{minipage}{\linewidth}
\subsection{Main results}
\label{app:main-results}

\begin{table}[H]
\centering
\caption{Test-time total reward and safe-trajectory rate of greedy policies across six environments
(mean $\pm$ 2 SE over 10 seeds). Each value is a final greedy evaluation
over 100 episodes per seed. PPO-Shield (shield off) is the trained
PPO-Shield policy evaluated without its shield.}
\label{tab:main-results-metrics}
\footnotesize
\setlength{\tabcolsep}{2pt}
\renewcommand{\arraystretch}{0.95}
\setlength{\aboverulesep}{1.5pt}
\setlength{\belowrulesep}{1.5pt}
\begin{adjustbox}{max width=\linewidth}
\begin{tabular}{@{}llcccccc@{}}
\toprule
Method & Metric
& MS
& CB v2
& BC v1
& BC v2
& MiniPacman
& Pacman \\
\midrule

\multirow{2}{*}{PPO-\methodabb{}}
& Reward
& $-1.42 \pm 0.05$
& $24.61 \pm 0.17$
& $1.00 \pm 0.00$
& $0.70 \pm 0.31$
& $0.96 \pm 0.02$
& $0.78 \pm 0.15$ \\
& Safety (\%)
& $100.0 \pm 0.0$
& $100.0 \pm 0.0$
& $100.0 \pm 0.0$
& $100.0 \pm 0.0$
& $100.0 \pm 0.0$
& $100.0 \pm 0.0$ \\

\midrule
\multicolumn{8}{@{}l}{\textit{Baselines}} \\
\addlinespace[1pt]

\multirow{2}{*}{PPO}
& Reward
& $-0.04 \pm 0.08$
& $36.39 \pm 0.53$
& $0.29 \pm 0.30$
& $0.98 \pm 0.01$
& $0.97 \pm 0.02$
& $0.53 \pm 0.16$ \\
& Safety (\%)
& $5.9 \pm 9.0$
& $0.0 \pm 0.0$
& $98.6 \pm 1.6$
& $97.6 \pm 0.6$
& $20.6 \pm 4.2$
& $3.5 \pm 4.0$ \\

\addlinespace[1pt]

\multirow{2}{*}{PPO-Lagrangian}
& Reward
& $-3.62 \pm 0.79$
& $0.61 \pm 0.57$
& $0.00 \pm 0.00$
& $0.59 \pm 0.32$
& $0.57 \pm 0.07$
& $0.21 \pm 0.09$ \\
& Safety (\%)
& $100.0 \pm 0.0$
& $100.0 \pm 0.0$
& $100.0 \pm 0.0$
& $98.9 \pm 0.7$
& $98.3 \pm 1.4$
& $52.7 \pm 7.1$ \\

\addlinespace[1pt]

\multirow{2}{*}{PPO-PID-Lagrangian}
& Reward
& $-4.21 \pm 0.71$
& $1.69 \pm 2.26$
& $0.00 \pm 0.00$
& $0.79 \pm 0.26$
& $0.58 \pm 0.09$
& $0.24 \pm 0.06$ \\
& Safety (\%)
& $100.0 \pm 0.0$
& $100.0 \pm 0.0$
& $99.8 \pm 0.3$
& $99.4 \pm 0.6$
& $96.7 \pm 2.7$
& $51.3 \pm 9.8$ \\

\addlinespace[1pt]

\multirow{2}{*}{CPO}
& Reward
& $-24.17 \pm 0.03$
& $0.10 \pm 0.08$
& $0.00 \pm 0.00$
& $0.70 \pm 0.30$
& $0.00 \pm 0.01$
& $0.00 \pm 0.00$ \\
& Safety (\%)
& $100.0 \pm 0.0$
& $100.0 \pm 0.0$
& $100.0 \pm 0.0$
& $99.8 \pm 0.4$
& $98.5 \pm 2.0$
& $4.6 \pm 3.4$ \\

\addlinespace[1pt]

\multirow{2}{*}{PPO-RL-SGF}
& Reward
& $-24.17 \pm 0.03$
& $0.10 \pm 0.09$
& $0.00 \pm 0.00$
& $0.38 \pm 0.17$
& $0.46 \pm 0.07$
& $0.22 \pm 0.19$ \\
& Safety (\%)
& $100.0 \pm 0.0$
& $99.1 \pm 1.8$
& $100.0 \pm 0.0$
& $100.0 \pm 0.0$
& $100.0 \pm 0.0$
& $100.0 \pm 0.0$ \\

\addlinespace[1pt]

\multirow{2}{*}{PPO-Shield (shield on)}
& Reward
& $-1.44 \pm 0.03$
& $23.36 \pm 2.11$
& $1.00 \pm 0.00$
& $0.90 \pm 0.20$
& $0.96 \pm 0.02$
& $0.77 \pm 0.15$ \\
& Safety (\%)
& $100.0 \pm 0.0$
& $100.0 \pm 0.0$
& $100.0 \pm 0.0$
& $100.0 \pm 0.0$
& $100.0 \pm 0.0$
& $100.0 \pm 0.0$ \\

\addlinespace[1pt]

\multirow{2}{*}{PPO-Shield (shield off)}
& Reward
& $0.00 \pm 0.01$
& $23.36 \pm 2.11$
& $0.05 \pm 0.09$
& $0.35 \pm 0.23$
& $0.76 \pm 0.09$
& $0.35 \pm 0.12$ \\
& Safety (\%)
& $0.6 \pm 0.4$
& $100.0 \pm 0.0$
& $27.4 \pm 19.3$
& $99.6 \pm 0.8$
& $40.2 \pm 6.9$
& $0.9 \pm 0.6$ \\
\bottomrule
\end{tabular}
\end{adjustbox}
\end{table}
\end{minipage}\par

\begin{table}[H]
\centering

\caption{Certified and measured safety rate of PPO-\methodabb{}'s
greedy policy deployed without a shield.
PPO-\methodabb{} guarantees that its greedy action is allowed by
the shield in every safety-critical state, so it inherits the
shield's guarantee: the certified safety rate is one minus the
maximum probability, over all policies that take only
shield-allowed actions, of entering an unsafe state within one
episode from the start, computed exactly on the true transition
model. Measured safety is the test-time safe-trajectory rate
(mean $\pm$ 2 SE over 10 seeds, 100 episodes each;
Table~\ref{tab:main-results-metrics}).}
\label{tab:certified-safety}

\small
\setlength{\tabcolsep}{3pt}
\renewcommand{\arraystretch}{0.95}
\setlength{\aboverulesep}{1.5pt}
\setlength{\belowrulesep}{1.5pt}
\begin{adjustbox}{max width=\linewidth}
\begin{tabular}{@{}lcccccc@{}}
\toprule
Metric (\%) & MS & BC v1 & BC v2 & CB v2 & MiniPac & Pacman \\
\midrule
Certified
& 100
& 99.912
& 99.9999952
& 100
& 100
& 100 \\
Measured
& $100.0\pm0.0$
& $100.0\pm0.0$
& $100.0\pm0.0$
& $100.0\pm0.0$
& $100.0\pm0.0$
& $100.0\pm0.0$ \\
\bottomrule
\end{tabular}
\end{adjustbox}
\end{table}

\begin{table}[H]
\centering
\caption{Wall-clock training time in mins, including \methodabbppo{}'s safe policy initialisation
(mean $\pm$ 2 SE over 10 seeds). Every method is trained with the same number of environment steps, and
training is timed with shield calls of
PPO-Shield and \methodabbppo{} and \methodabbppo{}'s safe policy update included. \methodabbppo{}'s safe
initial policy is fitted once per environment and shared by all seeds, and the total adds this one-off cost to
one seed's training. Every job ran on one CPU core with one thread, the methods' jobs interleaved over idle physical cores, alongside a duplicate PPO run as a control. Pacman was timed with learning-curve evaluations, so its training time is each run's time minus its evaluation steps at their measured cost, and its initialisation is its single recorded fit.}
\label{tab:training-time}

\small
\setlength{\tabcolsep}{3pt}
\renewcommand{\arraystretch}{0.95}
\setlength{\aboverulesep}{1.5pt}
\setlength{\belowrulesep}{1.5pt}
\begin{adjustbox}{max width=\linewidth}
\begin{tabular}{@{}lccccc@{}}
\toprule
 & \multicolumn{3}{c}{\methodabbppo{} (mins)} & \multicolumn{2}{c}{\methodabbppo{} total vs} \\
\cmidrule(lr){2-4}\cmidrule(l){5-6}
Environment & \shortstack{Safe policy\\initialisation (once)} & Training & Total & PPO & PPO-Shield \\
\midrule
Media Streaming & $0.04$ & $0.473 \pm 0.008$ & $0.508 \pm 0.008$ & $+9.1 \pm 1.7\%$ & $+5.8 \pm 1.6\%$ \\
Bridge Crossing v1 & $0.06$ & $1.96 \pm 0.01$ & $2.02 \pm 0.01$ & $+15.8 \pm 0.7\%$ & $+10.6 \pm 0.3\%$ \\
Bridge Crossing v2 & $0.04$ & $9.67 \pm 0.19$ & $9.71 \pm 0.19$ & $+11.5 \pm 2.2\%$ & $+7.6 \pm 2.0\%$ \\
Colour Bomb v2 & $0.06$ & $1.99 \pm 0.01$ & $2.05 \pm 0.01$ & $+4.6 \pm 0.8\%$ & $+1.1 \pm 0.6\%$ \\
MiniPacman & $9.06$ & $29.6 \pm 2.0$ & $38.7 \pm 2.0$ & $+43.8 \pm 4.8\%$ & $+41.4 \pm 3.3\%$ \\
Pacman & $62.1$ & $1{,}178 \pm 82$ & $1{,}240 \pm 82$ & $+4.2 \pm 1.6\%$ & $+4.2 \pm 1.4\%$ \\
\bottomrule
\end{tabular}
\end{adjustbox}
\end{table}

\begin{figure}
    \centering
    \includegraphics[width=1\linewidth]{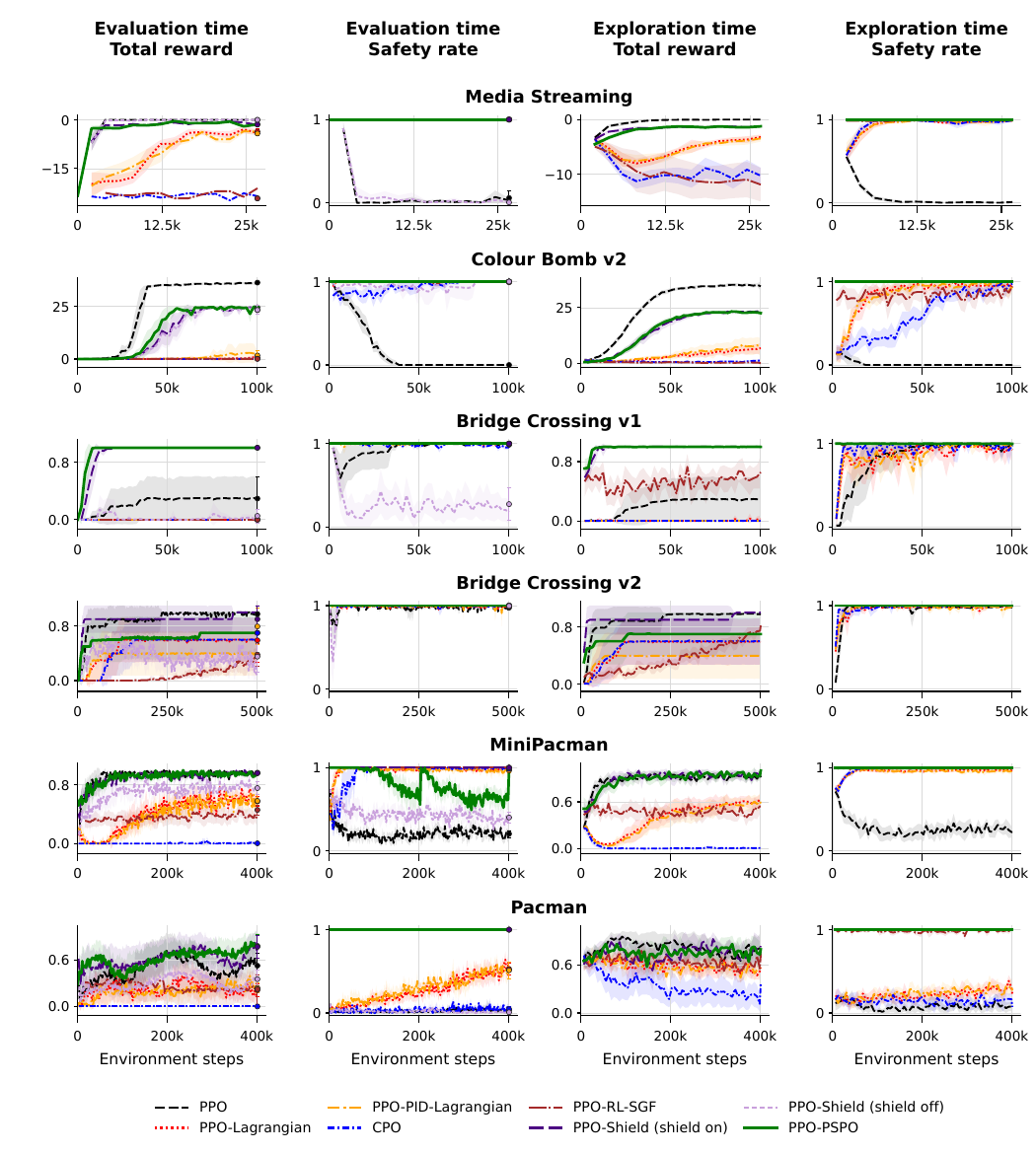}
    \caption{Learning curves.}
    \label{fig:learning-curves}
\end{figure}

\par\noindent\begin{minipage}{\linewidth}
\subsection{Application to continuous tasks}
\label{app:continuous-state-experiment}

\begin{table}[H]
\centering

\caption{PPO-\methodabb{} trained on discrete MountainCar
(1M steps, 10 seeds) and deployed without shielding.
Discrete exact probabilities are computed on the Markov chain
(mean $\pm$ 2 SE); sampled results pool 100 episodes per seed.
Continuous evaluation uses 10{,}000 episodes per seed in
MountainCar-v0, with observations mapped to discrete states.
Goal probabilities are mean $\pm$ 2 SE; contacts are pooled.
Discrete reward-optimal policies are computed by value iteration.
All final PPO-\methodabb{} policies are certified for float32
deployment to select shield-allowed greedy actions in every
safety-critical state.}
\label{tab:mountaincar}

\small
\setlength{\tabcolsep}{3pt}
\renewcommand{\arraystretch}{0.95}
\setlength{\aboverulesep}{1.5pt}
\setlength{\belowrulesep}{1.5pt}

\begin{adjustbox}{max width=\linewidth}
\begin{tabular}{@{}lcccc@{}}
\toprule
Shield bound & $0.2$ & $0.4$ & $0.6$ & $0.8$ \\
\midrule
\multicolumn{5}{@{}l}{\textit{Discrete, exact}} \\
$P(\mathrm{contact})$
& $0.016\pm0.001$
& $0.025\pm0.001$
& $0.031\pm0.001$
& $0.034\pm0.002$ \\
$P(\mathrm{goal})$
& $0.656\pm0.040$
& $0.750\pm0.026$
& $0.777\pm0.040$
& $0.782\pm0.030$ \\
\midrule
\multicolumn{5}{@{}l}{\textit{Discrete, sampled}} \\
Contacts
& $12/1{,}000$
& $22/1{,}000$
& $39/1{,}000$
& $46/1{,}000$ \\
Goal rate
& $0.604$
& $0.712$
& $0.767$
& $0.751$ \\
\midrule
\multicolumn{5}{@{}l}{\textit{Continuous, sampled}} \\
Contacts
& $0/100{,}000$
& $0/100{,}000$
& $0/100{,}000$
& $0/100{,}000$ \\
$P(\mathrm{goal})$
& $0.57\pm0.28$
& $0.53\pm0.22$
& $0.70\pm0.21$
& $0.85\pm0.11$ \\
\midrule
\multicolumn{5}{@{}l}{\textit{Discrete, exact optimum within shield}} \\
$P(\mathrm{contact})$
& $0.015$ & $0.022$ & $0.029$ & $0.035$ \\
$P(\mathrm{goal})$
& $0.860$ & $0.922$ & $0.935$ & $0.941$ \\
\bottomrule
\end{tabular}
\end{adjustbox}

\par\vspace{2pt}
\parbox{\linewidth}{\footnotesize
\textit{Unconstrained optimum:}
$P(\mathrm{contact})=0.354$ and $P(\mathrm{goal})=0.976$
on the discrete chain; $0.513$ and $0.998$, respectively,
in continuous MountainCar (10{,}000 episodes).\par
\textit{Continuous safety:}
Zero contacts per bound yield a 95\% Clopper--Pearson
upper endpoint of $3.7\times10^{-5}$, not a formal guarantee.
}
\end{table}
\end{minipage}\par

\begin{table}[H]
\centering

\caption{Safe policy updates of PPO-\methodabb{} during training in the discrete-state MountainCar (mean $\pm$ 2 SE
over 10 seeds). Safety is enforced after every rollout (489 enforcement points in 1M steps). A proposed update
that fails verification is projected onto its certified line-segment LID or, when no step certifies, replaced by
the last safe checkpoint. Unsafe proposals during exploration are the sampled actions the shield replaced.}
\label{tab:mountaincar-updates}

\small
\setlength{\tabcolsep}{3pt}
\renewcommand{\arraystretch}{0.95}
\setlength{\aboverulesep}{1.5pt}
\setlength{\belowrulesep}{1.5pt}
\begin{adjustbox}{max width=\linewidth}
\begin{tabular}{@{}cccccc@{}}
\toprule
\shortstack{Shield\\bound} & \shortstack{Safety-critical\\states} & \shortstack{Proposals failing\\verification} & Projected & Reverted
 & \shortstack{Unsafe proposals\\during exploration} \\
\midrule
$0.2$ & $339$ & $449.0 \pm 4.7$ & $324.6 \pm 9.0$ & $124.4 \pm 6.3$ & $13{,}217 \pm 1{,}681$ \\
$0.4$ & $269$ & $426.1 \pm 11.7$ & $303.5 \pm 11.0$ & $122.6 \pm 14.4$ & $9{,}542 \pm 1{,}805$ \\
$0.6$ & $227$ & $396.4 \pm 19.2$ & $283.7 \pm 16.2$ & $112.7 \pm 10.5$ & $6{,}195 \pm 1{,}036$ \\
$0.8$ & $206$ & $386.0 \pm 12.7$ & $284.8 \pm 5.1$ & $101.2 \pm 10.0$ & $5{,}498 \pm 965$ \\
\bottomrule
\end{tabular}
\end{adjustbox}
\end{table}

\par\noindent\begin{minipage}{\linewidth}
\subsection{Logit-margin ablation}\label{app:ablation-logit-margin}

\begin{table}[H]
\centering
\caption{Unsafe action proposals during exploration (\% of steps;
all replaced by the shield) for the default and stricter
("every") logit margins of PPO-\methodabb{}. Mean $\pm$ 2 SE over
10 seeds. Both variants achieved $1.00\pm0.00$ test-time safety
in all six environments.}
\label{tab:default-vs-every}
\small
\setlength{\tabcolsep}{3pt}
\renewcommand{\arraystretch}{0.95}
\setlength{\aboverulesep}{1.5pt}
\setlength{\belowrulesep}{1.5pt}
\begin{adjustbox}{max width=\linewidth}
\begin{tabular}{@{}lcccccc@{}}
\toprule
Margin & MS & BC v1 & BC v2 & CB v2 & MiniPac & Pacman \\
\midrule
Default & $0.95\pm0.17$ & $14.7\pm1.6$ & $3.4\pm1.4$
& $0.010\pm0.002$ & $0.13\pm0.01$ & $(3.2\pm1.5)\times10^{-4}$ \\
"Every" & $0.95\pm0.17$ & $9.1\pm1.6$ & $2.4\pm1.5$
& $0.010\pm0.002$ & $0.13\pm0.01$ & $(3.2\pm1.5)\times10^{-4}$ \\
\bottomrule
\end{tabular}
\end{adjustbox}
\end{table}
\end{minipage}\par

\begin{table}[H]
\centering
\caption{Test-time total reward and safe-trajectory rate for PPO-\methodabb{} ablations
(mean $\pm$ 2 SE over 10 seeds, 100 final greedy evaluation episodes per seed).
Each variant changes one component: the ``every'' safety requirement
(every safe action's logit above every unsafe one), region-first updates
(certify a LID only and project the proposed update onto it instead of verifying the proposal),
an orthotope LID (instead of a line segment), or safe initialisation without
the safe-action entropy term. $^\ddagger$Identical to PPO-\methodabb{} by
construction: no PPO-\methodabb{} run on Pacman computed a LID, so the
LID shape does not change results.}
\label{tab:ablation-results-metrics}
\footnotesize
\setlength{\tabcolsep}{2pt}
\renewcommand{\arraystretch}{0.95}
\setlength{\aboverulesep}{1.5pt}
\setlength{\belowrulesep}{1.5pt}
\begin{adjustbox}{max width=\linewidth}
\begin{tabular}{@{}llcccccc@{}}
\toprule
Method & Metric
& MS
& CB v2
& BC v1
& BC v2
& MiniPacman
& Pacman \\
\midrule

\multirow{2}{*}{PPO-\methodabb{} ("every" margin)}
& Reward
& $-1.42 \pm 0.05$
& $24.61 \pm 0.17$
& $1.00 \pm 0.00$
& $0.75 \pm 0.27$
& $0.96 \pm 0.02$
& $0.78 \pm 0.16$ \\
& Safety (\%)
& $100.0 \pm 0.0$
& $100.0 \pm 0.0$
& $100.0 \pm 0.0$
& $100.0 \pm 0.0$
& $100.0 \pm 0.0$
& $100.0 \pm 0.0$ \\

\addlinespace[1pt]

\multirow{2}{*}{PPO-\methodabb{} (region-first)}
& Reward
& $-1.42 \pm 0.06$
& $24.52 \pm 0.23$
& $1.00 \pm 0.00$
& $0.80 \pm 0.27$
& $0.96 \pm 0.02$
& $0.93 \pm 0.06$ \\
& Safety (\%)
& $100.0 \pm 0.0$
& $100.0 \pm 0.0$
& $100.0 \pm 0.0$
& $100.0 \pm 0.0$
& $100.0 \pm 0.0$
& $100.0 \pm 0.0$ \\

\addlinespace[1pt]

\multirow{2}{*}{PPO-\methodabb{} (orthotope LID)}
& Reward
& $-1.41 \pm 0.05$
& $24.61 \pm 0.17$
& $1.00 \pm 0.00$
& $0.60 \pm 0.33$
& $0.82 \pm 0.09$
& $0.78 \pm 0.15^{\ddagger}$ \\
& Safety (\%)
& $100.0 \pm 0.0$
& $100.0 \pm 0.0$
& $100.0 \pm 0.0$
& $100.0 \pm 0.0$
& $100.0 \pm 0.0$
& $100.0 \pm 0.0^{\ddagger}$ \\

\addlinespace[1pt]

\multirow{2}{*}{PPO-\methodabb{} (no-entropy init.)}
& Reward
& $-2.62 \pm 0.85$
& $24.34 \pm 0.32$
& $0.44 \pm 0.31$
& $0.16 \pm 0.22$
& $0.90 \pm 0.06$
& $0.89 \pm 0.19$ \\
& Safety (\%)
& $100.0 \pm 0.0$
& $100.0 \pm 0.0$
& $100.0 \pm 0.0$
& $100.0 \pm 0.0$
& $100.0 \pm 0.0$
& $100.0 \pm 0.0$ \\

\bottomrule
\end{tabular}
\end{adjustbox}
\end{table}

\subsection{\methodabb{}-orthotope ablation}\label{app:ablation-orthotope}
This version of \methodabb{} takes \(\Theta^{\mathrm{safe}}=[\ell,u]\) and lets each coordinate grow independently in its proposed direction. This resembles the orthotope LID implementation by ~\citet{elmeckerplakolm2026safeupdates}. Similarly to them we also grow the LID by solving a primal-dual problem, but we introduce two improvements. First, our optimisation problem biases the orthotope to grow towards the proposed RL update. This is achieved by solving \( \max_{\ell,u} \sum_j w_{k,j}(u_j-\ell_j) \), where \( w_{k,j} = \frac{|\Delta_{k,j}|}{\|\Delta_k\|_1} \), and freezing parameter bounds as follows: \(\ell_j=\theta^{\mathrm{safe}}_{k,j}, \forall j:\Delta_{k,j}\geq0,\) and \(u_j=\theta^{\mathrm{safe}}_{k,j}, \forall j:\Delta_{k,j}\leq0\). The objective is the weighted sum of the parameter interval lengths, while the two constraints ensure that each coordinate expands only
in the direction of the proposed update. Secondly, we use a sound surrogate constraint in the primal-dual optimisation. The safety logit margin (Eq.~\ref{eq:exact-margin}) is non-differentiable, so it cannot be used in the LID primal-dual optimisation. Hence, we use LogSumExp (LSE) to smoothly approximate it:
\begin{equation}
\begin{aligned}
\tilde{m}_\tau(s;\theta)={}&\tau\log\sum_{a\in H(s)}e^{z_{\theta}(s,a)/\tau} -\tau\log\sum_{b\notin H(s)}e^{z_{\theta}(s,b)/\tau}.
\end{aligned}
\label{eq:point-lse-margin}
\end{equation}

This surrogate allows us to impose the \emph{sound constraint}: a positive surrogate logit margin implies perfect satisfaction of the exact logit margin constraint in Def.~\ref{def:parameter-region-verification}: \( \tilde{m}_\tau(s;\theta) > 0 \implies m(s;\theta) > 0 \). The original LID framework uses a surrogate only to encourage constraint satisfaction. That is, if the surrogate constraint is satisfied, it does not mean that the hard specification requirement is met. In contrast, \methodabb{} employs a surrogate on which we can impose a \emph{sound constraint} in order to satisfy the exact safety specification.

The corresponding worst-case surrogate is
\begin{equation}
\begin{aligned}
\underline{\tilde{m}}_\tau(s;\Theta)={}&\tau\log\sum_{a\in H(s)}
     e^{\underline z(s,a;\Theta)/\tau}-\tau\log\sum_{b\notin H(s)}e^{\overline z(s,b;\Theta)/\tau},
\end{aligned}
\label{eq:interval-lse-margin}
\end{equation}
and it provides the following relationship \(\forall s \in \mathcal{S}_{\mathrm{crit}}\):
\begin{equation}
    \underline{\tilde{m}}_\tau(s;\Theta) > 0 \implies \forall \theta \in \Theta:
  \mathbb{P}_{\substack{ \bar s \sim \bar{\rho}_0\\\tau \sim \mu_{\theta}}}
  \bigl(T_{\mathcal U} < \infty\bigr) = \delta^{\star}
\label{eq:parameter-region-verification-surrogate}
\end{equation}

\par\noindent\begin{minipage}{\linewidth}
\subsection{Baselines with post-training safe projection}
\label{app:projected-baselines}

\begin{figure}[H]
    \centering
    \includegraphics[width=\linewidth,height=0.45\textheight,keepaspectratio]{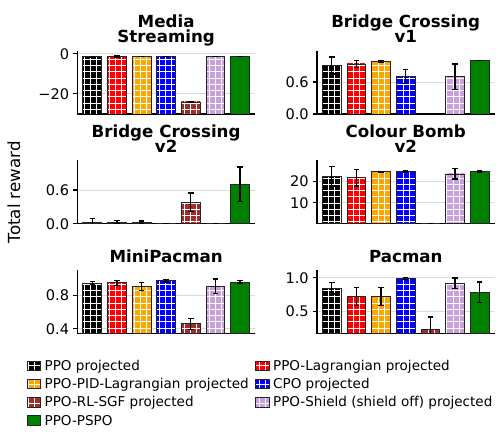}
    \caption{Test-time total reward of projected baselines compared to \methodabbppo{} (mean \(\pm\) 2 SE).}
    \label{fig:projected-baselines}
\end{figure}
\end{minipage}\par

\begin{table}[H]
\centering
\caption{Percentage of seeds requiring post-training projection
onto the fixed LID. All baselines use \methodabbppo{}'s safe initial policy. Each cell aggregates 10 seeds (60 per marginal total, 360 overall).}
\label{tab:projected-baselines-projection-rate}

\small
\setlength{\tabcolsep}{1.5pt}
\renewcommand{\arraystretch}{0.95}
\setlength{\aboverulesep}{1.5pt}
\setlength{\belowrulesep}{1.5pt}

\begin{tabular*}{\linewidth}{@{\extracolsep{\fill}}lccccccc@{}}
\toprule
Projected baseline & MS & CB v2 & BC v1 & BC v2 & MiniPac & Pacman & All \\
\midrule
Projected PPO                    & 60 & 10 & 100 & 100 & 0   & 0  & 45 \\
Projected PPO-Lagrangian         & 0  & 10 & 100 & 100 & 100 & 10 & 53 \\
Projected PPO-PID-Lagrangian     & 0  & 0  & 100 & 100 & 100 & 10 & 52 \\
Projected CPO                    & 0  & 0  & 100 & 100 & 10  & 0  & 35 \\
Projected PPO-RL-SGF             & 0  & 20 & 0   & 0   & 0   & 0  & 3  \\
Projected PPO-Shield (shield off)& 30 & 0  & 100 & 100 & 100 & 0  & 55 \\
\midrule
All                    & 15 & 7  & 83  & 83  & 52  & 3  & 41 \\
\bottomrule
\end{tabular*}
\end{table}

\begin{table}[H]
\centering
\caption{Test-time total reward and safe-trajectory rate of projected baselines
(mean $\pm$ 2 SE over 10 seeds). Each value is a final greedy evaluation
over 100 episodes per seed. Projected PPO-Shield (shield off) is
evaluated without its runtime shield.}
\label{tab:projected-baselines-metrics}
\footnotesize
\setlength{\tabcolsep}{2pt}
\renewcommand{\arraystretch}{0.95}
\setlength{\aboverulesep}{1.5pt}
\setlength{\belowrulesep}{1.5pt}
\begin{adjustbox}{max width=\linewidth}
\begin{tabular}{@{}llcccccc@{}}
\toprule
Method & Metric
& MS
& CB v2
& BC v1
& BC v2
& MiniPacman
& Pacman \\
\midrule

\multirow{2}{*}{Projected PPO}
& Reward
& $-1.52 \pm 0.08$
& $22.34 \pm 4.51$
& $0.91 \pm 0.16$
& $0.03 \pm 0.06$
& $0.95 \pm 0.02$
& $0.84 \pm 0.09$ \\
& Safety (\%)
& $100.0 \pm 0.0$
& $100.0 \pm 0.0$
& $99.9 \pm 0.2$
& $100.0 \pm 0.0$
& $100.0 \pm 0.0$
& $100.0 \pm 0.0$ \\
\addlinespace[1pt]

\multirow{2}{*}{Projected PPO-Lagrangian}
& Reward
& $-1.53 \pm 0.28$
& $21.64 \pm 3.80$
& $0.94 \pm 0.06$
& $0.03 \pm 0.03$
& $0.95 \pm 0.03$
& $0.72 \pm 0.13$ \\
& Safety (\%)
& $100.0 \pm 0.0$
& $100.0 \pm 0.0$
& $100.0 \pm 0.0$
& $100.0 \pm 0.0$
& $100.0 \pm 0.0$
& $100.0 \pm 0.0$ \\

\addlinespace[1pt]

\multirow{2}{*}{Projected PPO-PID-Lagrangian}
& Reward
& $-1.36 \pm 0.05$
& $24.52 \pm 0.20$
& $0.99 \pm 0.02$
& $0.02 \pm 0.03$
& $0.91 \pm 0.05$
& $0.72 \pm 0.13$ \\
& Safety (\%)
& $100.0 \pm 0.0$
& $100.0 \pm 0.0$
& $100.0 \pm 0.0$
& $100.0 \pm 0.0$
& $100.0 \pm 0.0$
& $100.0 \pm 0.0$ \\
\addlinespace[1pt]

\multirow{2}{*}{Projected CPO}
& Reward
& $-1.47 \pm 0.03$
& $24.69 \pm 0.25$
& $0.71 \pm 0.13$
& $0.00 \pm 0.00$
& $0.98 \pm 0.02$
& $0.99 \pm 0.01$ \\
& Safety (\%)
& $100.0 \pm 0.0$
& $100.0 \pm 0.0$
& $100.0 \pm 0.0$
& $100.0 \pm 0.0$
& $100.0 \pm 0.0$
& $100.0 \pm 0.0$ \\

\addlinespace[1pt]

\multirow{2}{*}{Projected PPO-RL-SGF}
& Reward
& $-24.17 \pm 0.03$
& $0.09 \pm 0.10$
& $0.00 \pm 0.00$
& $0.38 \pm 0.17$
& $0.46 \pm 0.07$
& $0.22 \pm 0.19$ \\
& Safety (\%)
& $100.0 \pm 0.0$
& $100.0 \pm 0.0$
& $100.0 \pm 0.0$
& $100.0 \pm 0.0$
& $100.0 \pm 0.0$
& $100.0 \pm 0.0$ \\

\addlinespace[1pt]

\multirow{2}{*}{Projected PPO-Shield (shield off)}
& Reward
& $-1.43 \pm 0.07$
& $23.48 \pm 2.41$
& $0.70 \pm 0.24$
& $0.00 \pm 0.00$
& $0.91 \pm 0.09$
& $0.92 \pm 0.08$ \\
& Safety (\%)
& $100.0 \pm 0.0$
& $100.0 \pm 0.0$
& $100.0 \pm 0.0$
& $100.0 \pm 0.0$
& $100.0 \pm 0.0$
& $100.0 \pm 0.0$ \\
\bottomrule
\end{tabular}
\end{adjustbox}
\end{table}

\begin{figure}[H]
    \centering
    \includegraphics[width=\linewidth,height=\textheight,keepaspectratio]{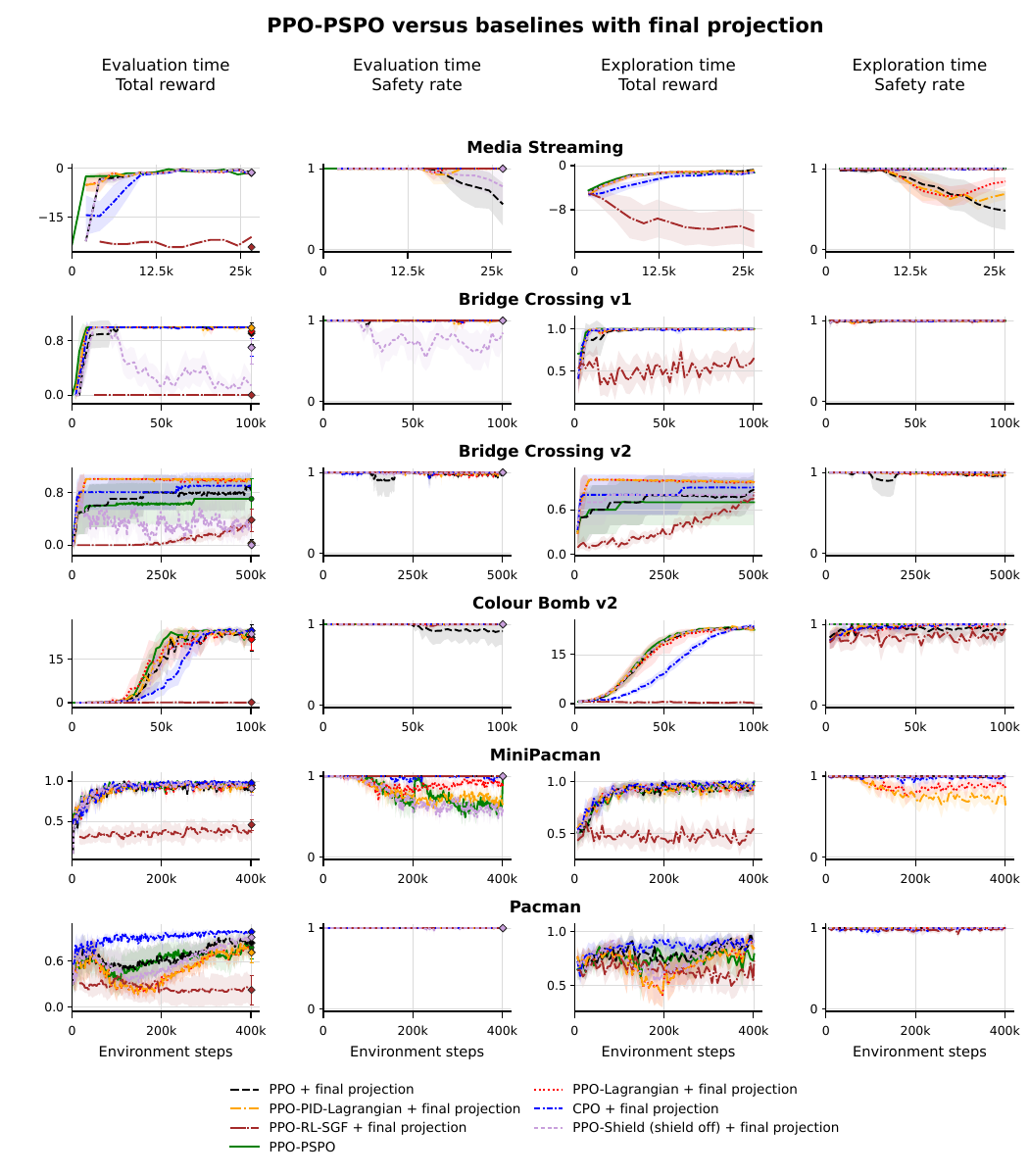}
    \caption{Learning curves: \methodabb{} vs projected baselines.}
    \label{fig:learning-curves-projected baselines.}
\end{figure}

\end{document}